\documentclass{article}
\usepackage{iclr2027_conference,times}
\iclrfinalcopy
\usepackage[T1]{fontenc}
\usepackage{amsmath,amssymb,mathtools}
\usepackage{booktabs}
\usepackage{capt-of}
\usepackage{enumitem}
\usepackage{graphicx}
\graphicspath{{figures/}}
\usepackage{url}
\usepackage{xcolor}
\definecolor{darkred}{RGB}{140,0,0}
\definecolor{darkblue}{RGB}{0,0,200}
\usepackage[breaklinks,colorlinks=true,citecolor=darkblue,linkcolor=darkred,urlcolor=darkred]{hyperref}
\usepackage{microtype}
\usepackage{pdflscape}
\usepackage{siunitx}

\newcommand{\states}{\mathcal{S}}
\newcommand{\actions}{\mathcal{A}}
\newcommand{\observations}{\mathcal{O}}

\title{Deep reinforcement learning agents represent and use task-dependent belief geometry}

\author{Alexandros Vardakostas,$^{1}$ \quad
Alexander Boyd,$^{1}$ \quad
Fernando E. Rosas$^{1-4}$\thanks{contact: \texttt{f.rosas@\{xorlabs.org,psych.ox.ac.uk\}}}\\
$^1$XOR Labs, London, UK\\
$^2$Centre for Eudaimonia and Human Flourishing, University of Oxford, Oxford, UK\\
$^3$Department of Informatics, University of Sussex, Brighton, UK\\
$^4$Department of Brain Sciences, Imperial College London, London, UK
}

\begin{document}
\maketitle

\begin{abstract}
Bayesian beliefs provide sufficient statistics for optimal control in partially observed environments, but it remains unclear whether agents trained end-to-end to maximize reward develop and use such representations.
Here we study transformer agents trained by policy gradients and fit affine probes to their residual streams, scanning for Bayesian posteriors.
Experiments show that transformer agents build and act on beliefs that track task-relevant information, with their granularity depending on the environment's dynamics and the reward function.
Interventions on the beliefs are found to be effective in modifying the agent's behavior in targeted ways.
Concretely, we demonstrate that interventions enable zero-shot transfer to unseen tasks or remove individual behaviors without affecting others.
These results suggest a learning-dependent analogue of the separation principle, in which the environment determines how beliefs are updated, the reward determines which beliefs are maintained, and the belief geometry offers a promising tool for steering the agent's behavior.

\end{abstract}

\section{Introduction}
\label{sec:introduction}

Under what conditions do agents build beliefs about latent environmental variables?
Being able to `read out' beliefs could allow us to understand an agent's capabilities and anticipate its behavior, and editing them could change what the agent does in predictable and targeted ways.

Classic theoretical results state that optimal policies in partially observed scenarios can be decomposed into an inference module that computes Bayesian beliefs over the environment's state, and a control module that plans based on those beliefs~\citep{kaelbling1998pomdp}.
Furthermore, the \emph{separation principle} in control theory shows that optimal controllers in idealized settings decompose into Kalman filtering and standard control over those estimates \citep{aastrom1965optimal,striebel1965sufficient,wonham1968separation}.
In their elegance, these theoretical results only show that optimal policies \emph{can} be factored into inference and control modules, but do not guarantee that agents \emph{must} implement policies in this manner.
After all, a policy network trained end-to-end via stochastic gradient ascent is shaped to generate actions that maximize reward, not to perform Bayesian inference.

Recent work has shown that Bayesian belief-like representations arise in the internal activations of recurrent neural
networks (RNNs)~\citep{lambrechts2022beliefrnn,hennig2023emergence,lievanoecho2025}, and also in transformers trained for next-token prediction~\citep{shai2024belief}.
However, this correlational evidence does not elucidate whether these representations play a causal role or are mere epiphenomena without downstream consequences.
If an agent acts on these beliefs, then altering them should change its behavior in predictable ways.
This leads to the following questions:
\begin{enumerate}
  \item Do belief-like representations arise in transformer-based agents trained via policy gradient methods, and what aspects of their environments do they track?
  \item Does the agent's policy act on these beliefs? And if so, is it possible to steer these representations to elicit or remove specific behavior?
\end{enumerate}

To address these questions, we study transformer agents trained to maximize reward through policy gradient methods and analyze the belief-like representations found in their residual stream. Belief decoding is done via action-conditioned probes, which extend the methodology of~\citet{shai2024belief} to partially observable Markov decision processes (POMDP).
Overall, our results show that transformer agents trained with policy-gradient methods on reward alone maintain, and act on, the beliefs their task requires. Concretely:
\begin{itemize}[leftmargin=1.2em,itemsep=2pt,topsep=2pt,parsep=0pt]
  \item Training refines the task-relevant part of the belief geometry. Which part is refined depends both on the environment's dynamics and on the reward.

  \item Interventions demonstrate that the policy acts only on the belief coordinates required by the task.

  \item Belief steering alters an agent's behavior in controllable ways, enabling zero-shot transfer to unseen tasks or selectively switching individual behaviors on or off.
\end{itemize}

Together, these results support a learning-dependent version of the separation principle: the environment determines how beliefs are updated, the reward determines which beliefs are maintained, and the beliefs that are
maintained are the ones through which the policy can be controlled.

\section{From belief-state optimality to learned beliefs}
\label{sec:theory}

\subsection{Beliefs in partially observable control}
\label{sec:pomdp-beliefs}

Consider a POMDP with latent states $S_t\in\states$, observations
$O_t\in\observations$, actions $A_t\in\actions$, transition kernel
$\kappa(s'| s,a)$, observation kernel $\nu(o| s)$, reward
$r(s,a)$, and discount factor $\gamma\in[0,1)$.  A history-dependent policy selects actions according to
  $A_t \sim \pi(\cdot\mid h_t)$, where $h_t=(o_0,a_0,\ldots,a_{t-1},o_t)$.
The Bayesian belief is the posterior $b_t(s)=\Pr(S_t=s| H_t=h_t)$, which updates after executing $A_t=a$ and observing $O_{t+1}=o$ as~\citep{kaelbling1998pomdp}
\begin{equation}
  b_{t+1}(s')
  \propto
    \nu(o\mid s')\sum_{s\in\states}\kappa(s'\mid s,a)b_t(s).
  \label{eq:bayes-update}
\end{equation}
This recursive update $b_{t+1}=\phi(b_t,a,o)$ implies that $b_{t+1}$ depends on $H_t$ only through $b_t$. One can build a \emph{belief MDP} with $b_t$ as states, $A_t$ as actions, and reward $\bar r(b,a)=\sum_s b(s)r(s,a)$, whose optimal policy pulls back to an optimal policy for the original POMDP~\citep{kaelbling1998pomdp}.

We consider belief states of transducer environments~\citep{barnett2015computational,boyd2016identifying},
which generalize POMDPs~\citep{rosas2025ai}.
For technical details, see Appendix~\ref{app:Transducer belief states}.

\subsection{A separation principle is not a learning guarantee}
\label{sec:separation-not-learning}

The above results, together with classic results from optimal control theory~\citep{aastrom1965optimal,striebel1965sufficient,wonham1968separation}, motivate an inference--control factorization of optimal policies \citep{rosas2026separation}:
\begin{equation}
  H_t \xrightarrow{\text{inference}} b_t
  \xrightarrow{\text{control}} \hat{\pi}(\cdot\mid b_t).
  \label{eq:separation}
\end{equation}
The inference block turns the history $H_t$ into the belief $b_t$ via Bayesian filtering~\citep{sarkka2023bayesian} using the environment's dynamics and observation kernels but not the reward. The control block uses the belief $b_t$ to generate a distribution over actions that maximize reward.

This factorization describes one possible realization of an optimal policy, but does not guarantee that a given optimizer will build it that way ---
the same history-to-action map can be implemented by a filter and controller, a large look-up table, or a computation without a legible intermediate stage~\citep{aaronson201310}.
However, the simplicity bias of deep learning gives reasons to expect the factored realization: networks tend to learn maps that factor through a low-dimensional intermediate representation~\citep{jacot2023bottleneck,huh2023lowrank}, training favors the most efficient of several equivalent circuits~\citep{varma2023grokking}, and transformers favor short-program solutions~\citep{bhattamishra2023,zhou2024rasp} and factored representations~\citep{shai2026transformers}.

\subsection{Task-sufficient beliefs}
\label{sec:task-sufficient}

Bayesian beliefs $b_t$ support general prediction of environmental states, being \textit{sufficient} to pursue any possible goal.
However, the full belief is in general \textit{not necessary} for building a policy that maximizes a given reward~\citep{castro2}.
Thus, resource-constrained agents pursuing a single objective may compress histories to only preserve reward-relevant information.

A classic condition for coarse-grained beliefs to preserve optimal control is bisimulation~\citep{givan2003equivalence}, which guarantees that states coarse-grained into the same block (i.e. $\psi(b)=\psi(b')$ for $\psi$ a coarse-graining mapping)
have equal rewards and identical transition
mass into every block under every action~\citep{castro2}:
\begin{align}
  \psi(b)=\psi(b')
  \Rightarrow
  \begin{dcases}
  \,\,\bar{r}(b,a)=\bar{r}(b',a),\\
  \sum_{x:\psi(x)=\bar{b}}\kappa(x\mid b,a)
  =\sum_{x:\psi(x)=\bar{b}}\kappa(x\mid b',a),
  \quad \forall \bar{b},a.
  \end{dcases}
  \label{eq:lumpability}
\end{align}
This connects lumpability of beliefs to reward-respecting state
abstraction~\citep{li2006stateabstraction,ni2024bridging}. These ideas are supported by prior work showing that RNNs trained to estimate value functions build belief-like representations that ignore irrelevant latent variables~\citep{lambrechts2022beliefrnn}.

\subsection{Hypotheses}
\label{sec:hypotheses}

Building on the ideas discussed above, our investigations are motivated by the conjecture that \emph{learners with resource limitations or simplicity biases build belief representations at the coarsest resolution sufficient for optimal control}.
This offers an explanation for the existence of belief-like representations in models not directly trained to represent beliefs.

Our experiments interrogate the following hypotheses implied by this conjecture:

\begin{itemize}
  \item[\textbf{H1}:] \textbf{Adaptive beliefs.} Training refines chiefly the belief coordinates that control requires.
  The required information is set by the dynamics of the environment and the reward signal.

  \item[\textbf{H2}:] \textbf{Causal role.}
  The policy acts on the belief coordinates its task requires. Steering
  these coordinates
  shifts behavior in the direction that belief predicts.
\end{itemize}

\section{Learning refines task-sufficient belief geometry in RL agents}
\label{sec:emergence}

\subsection{Extending probing under closed-loop control}
\label{sec:transducer}

To study the extent to which agents build beliefs, we extend the methodology introduced by~\citet{shai2024belief} --- who found that the geometry of belief states can be uncovered by fitting a linear probe to the transformer's residual stream activations when trained on next-token prediction.  A crucial difference between the predictive setting and closed-loop RL is that the same observation can imply different beliefs depending on what the agent did.
To account for this, we extend the probe's target construction to POMDPs by conditioning the Bayesian update on executed actions.

This is implemented using the bidirectional mixed-state matrix (BDMSM) recursion for forward-belief updating introduced by \citet{rosas2025ai}.
Concretely, on each rollout we compute the exact belief $b_t$ by iterating Eq.~\eqref{eq:bayes-update} along the realized history, with the kernel of each step selected by the action the agent executed.
The policy's own action probabilities do not enter this update, because the policy depends on the latent state only through the history.
We then
fit an affine map from its residual-stream activation at step $t$ to $b_t$ by ridge regression on one set of rollouts, and report its error on independent rollouts as $1-R^2=\mathrm{MSE}/\mathrm{Var}(b_t)$.
More details can be found in Appendix~\ref{app:Transducer belief states}.

\subsection{Decoding beliefs from an agent's residual stream}
\label{sec:passive}

Using the techniques described above, we investigated whether transformer agents trained to maximize reward develop a representation of the Bayesian posterior in their residual stream, despite receiving no belief supervision. For this, we follow \citet{shai2024belief} by building a training environment using a variant of \textsc{Mess3} --- a hidden Markov process with three latent states and three possible emitted symbols, whose Bayesian belief states have a nontrivial fractal geometry. The states are $\{1,2,3\}$ and the tokens $\{\mathrm A,\mathrm B,\mathrm C\}$; at each step the state stays with probability $0.9$ or moves to each other state with probability $0.05$, and then emits its own token (A, B, C for states 1, 2, 3) with probability $0.85$ or each other token with probability $0.075$ (see Appendix~\ref{app:environments}).

We trained a transformer policy with proximal policy optimization (PPO)~\citep{schulman2017ppo}, using a reward of 1 when actions match the next token and 0 otherwise (see Appendix~\ref{app:training}).
Thus, in this first experiment actions affect the reward but do not feed back into the environment, making this setting equivalent to a contextual bandit~\citep{foster2020beyond}.

\begin{figure}[t]
  \centering
  \includegraphics{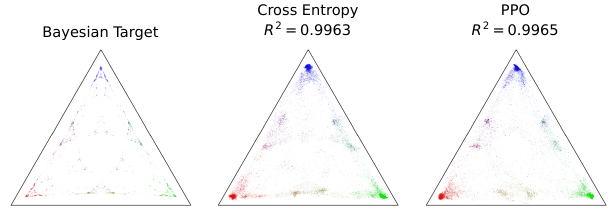}
  \caption{
  \small\textbf{Transformer agents represent Bayesian belief geometry.}
\textbf{(Left)} Exact Bayesian beliefs over the three hidden states of \textsc{Mess3}. \textbf{(Middle, right)} Decodings of these beliefs from the residual stream activations of transformers trained with cross-entropy and PPO, after the final layer normalization. Each point is one history, colored by the weights given to each target.
}
  \label{fig:token-simplex}
\end{figure}

Results show that training improves the agent's linear representation of Bayesian beliefs in its residual stream to high accuracy --- comparable to that of a control minimizing cross-entropy loss (see Figure~\ref{fig:token-simplex}).
This extends results identifying beliefs from transformers trained for next-token prediction~\citep{shai2024belief,piotrowski2025constrained,shai2026transformers} and RNN-based agents~\citep{lambrechts2022beliefrnn,hennig2023emergence,lievanoecho2025}.

\vspace{-0.1cm}
\subsection{Reconstructed beliefs correspond to control requirements}
\label{sec:reward-resolution}
\vspace{-0.1cm}

\begin{figure}[t]
  \centering
  \includegraphics[width=0.95\columnwidth]{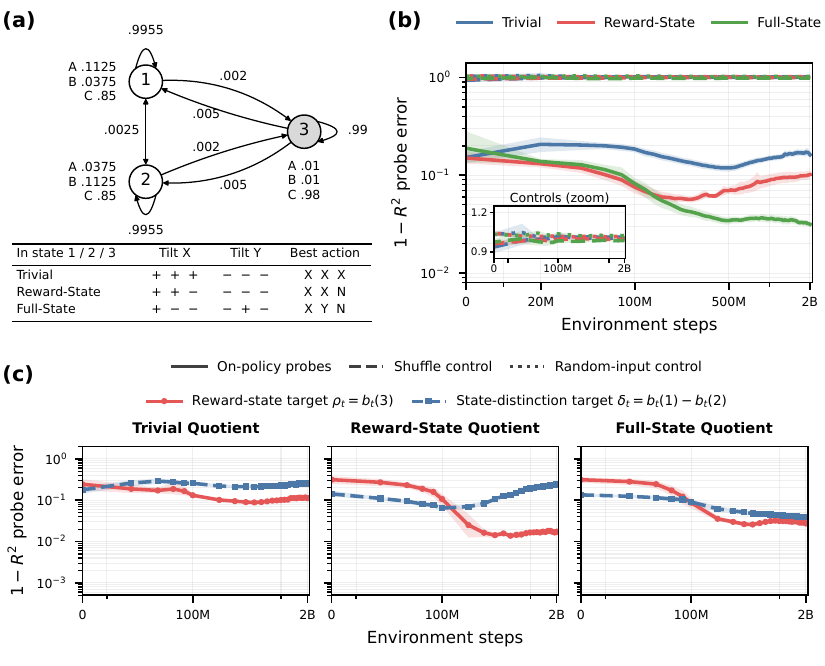}

\caption{
\small\textbf{Control demands determine which beliefs are developed.}
\textbf{(a)} Environment shared by all conditions: \textsc{Noop} transition probabilities (rounded) and token emissions; state 3 is rewarded. A tilt multiplies ($+$) or divides ($-$) the next-step odds of state 3; the best action (N: \textsc{Noop}) maximizes them.
\textbf{(b)} Held-out probe error for the full belief $b_t$ during training in the three conditions; dashed and dotted lines (magnified in the inset) are the history-shuffle and random-input controls.
\textbf{(c)} Error for the reward-state coordinate ($\rho_t = b_t(3)$, solid) and the state-distinction coordinate ($\delta_t = b_t(1) - b_t(2)$, dashed) in each condition.
Plots show means over 15 seeds and pointwise 95\% seed-bootstrap intervals; step axes are linear up to 20M and logarithmic beyond.}

  \label{fig:ladder-results}
\end{figure}

We next asked whether the decoded belief depends on what the task requires the agent to distinguish.
To study this, we built a \emph{belief-quotient ladder}: three controlled three-state POMDPs arranged by increasing requirements for state-action resolution.
In all three POMDPs, states 1 and 2 have symmetric baseline dynamics but different emissions, and state 3 is the only rewarding state (see Figure~\ref{fig:ladder-results}a).
Each POMDPs admits three actions which alter the environment's dynamics, making this second experiment more challenging than the first.
The effects of the actions differ across the POMDPs:
in \textsc{Trivial Quotient}, the same action is optimal in every state;
in \textsc{Reward-State Quotient}, the optimal action depends only on whether $S_t\in\{1,2\}$ or $S_t=3$;
and in \textsc{Full-State Quotient}, it differs across all three states.
The agent observes the current token and its previous action.
We train transformer agents with complete-episode REINFORCE, using 15 seeds per condition. See Appendix~\ref{app:belief-quotient-ladder} for details about architecture, optimization, and probe construction.

All runs in our experiments reach stable reward-state occupancy well above baseline.
Yet, the coarser the distinctions needed for control, the worse a linear probe recovers the full belief $b_t$ (Figure~\ref{fig:ladder-results}b). Shuffled or random inputs bring the error back to the no-information level.

To measure which part of the belief is refined, we split $b_t$ into two scalar probe targets: $\rho_t = b_t(3)$, the probability of the reward state, and $\delta_t = b_t(1) - b_t(2)$, the balance between the two non-rewarding states, where $b_t(i)=\Pr(S_t=i|H_t=h_t)$.
The optimal action depends on both under \textsc{Full-State Quotient}, on $\rho_t$ alone under \textsc{Reward-State Quotient}, and on neither under \textsc{Trivial Quotient}.
From initialization to the final checkpoint, both errors fall under \textsc{Full-State Quotient} --- roughly 11-fold for $\rho_t$ and 3.5-fold for $\delta_t$ (Figure~\ref{fig:ladder-results}c).
Under \textsc{Reward-State Quotient}, $\rho_t$ error falls roughly 18-fold while $\delta_t$ error rises roughly $1.7\times$.
Under \textsc{Trivial Quotient} the changes are the smallest: $\rho_t$ error falls roughly twofold and $\delta_t$ error rises roughly $1.4\times$.

Part of these scores can be attributed to competent performance alone, since the action a history calls for is informative about $b_t$.
We therefore also probe within each greedy-action class, comparing each trained network with its own initialization on identical histories (Appendix~\ref{app:within-class}).
Within a class, training raises the variance explained for $b_t$ from $0.840$ to $0.951$ under \textsc{Full-State Quotient}; under \textsc{Reward-State Quotient} it raises it for $\rho_t$ ($0.902$ to $0.968$) and lowers it for $\delta_t$ ($0.875$ to $0.798$).
Training thus refines the belief inside decision regions, along the coordinates that control requires and not along the others.

While \textsc{Reward-State Quotient} depends mainly on the partition $\{\{1,2\},\{3\}\}$, there are at least two ways an agent could
implement this: either computing the full three-state posterior and exposing only $b_t(3)$ to the controller, or coarsening the observations using $g(\mathrm A)=g(\mathrm B)$ and $g(\mathrm C)=\mathrm C$ and then recursively updating a self-contained two-state filter.
This gives rise to a two-state POMDP, with a resulting coarse-grained belief $c_t=(c_t[\{1,2\}],c_t[\{3\}])$ (see Appendix~\ref{app:belief-quotient-ladder} for details).

Although $c_t[\{3\}]$ and $\rho_t$ both estimate the probability of
state 3, they condition on different histories, since only $\rho_t$ uses the identity of tokens A and B (see also~\cite{rosas2025symmetries}).
We therefore compare probes of the full belief $b_t$ and the exact quotient target $c_t[\mathcal B]$, where $\mathcal B=\{3\}$, on paired \textsc{Reward-State Quotient} rollouts (Appendix Figure~\ref{fig:coarse-filter}b). At initialization their mean errors are $0.1514$ and $0.3115$, with $b_t$ lower in 13 of 15 seeds. At the final checkpoint the ordering reverses: $b_t$ has error $0.1019$ and $c_t[\mathcal B]$ has error $0.0158$. The quotient target is better in all 15 seeds, by a ratio of means of about $6.4$ and at least $4.4$ in each seed. As a control, \textsc{Full-State Quotient} gives lower error for $b_t$ ($0.0316$) than for a merged-token filter ($0.0453$), in all 15 seeds. This control target is the reward-state marginal obtained after merging A/B tokens, not an exact two-state quotient: \textsc{Full-State Quotient} is not lumpable under $\{\{1,2\},\{3\}\}$.

\subsection{Steering beliefs redirects behavior}
\label{sec:belief-steering}

The analyses above show which beliefs are decodable, but they cannot evaluate whether these representations are effectively being used by the policy.
To test the causal relevance of belief representations, we extend ideas presented by \cite{balcells2026large} to a POMDP setting employing interventions using an affine activation-to-belief decoder $D$ and an affine belief-to-activation map $E$, both fitted by least squares.
The steered activation can be expressed as
\begin{equation}
  x_t' = x_t + \lambda \big[\, b_t^{*} - D(x_t) \,\big] E,
  \label{eq:belief-intervention}
\end{equation}
where $b_t^{*}$ is the belief one wishes the agent to have, $x_t$ the current activations, and $\lambda$ is a hyperparameter that controls the strength of the intervention.

We use interventions to address the question raised in Section~\ref{sec:reward-resolution} regarding
the \textsc{Reward-State Quotient} agent tracking the reward-state probability ($\rho_t$) but not the split between states 1 and 2 ($\delta_t$), and the \textsc{Full-State Quotient} agent tracking both.
Steering allows us to test this directly: in all 15 training seeds of each condition, we write a belief in which one coordinate is altered and the other is preserved: either $\rho_t$ is replaced by $1-\rho_t$, or the beliefs in states 1 and 2 are exchanged.

Results show that altering $\rho_t$ drives reward-state occupancy below the random-action level ($0.096$ and $0.106$, respectively) in both agents: from $0.413$ to $0.085$ in the \textsc{Full-State Quotient} agent and from $0.436$ to $0.087$ in the \textsc{Reward-State
Quotient} agent. Altering $\delta_t$ changes $46\%$ of the \textsc{Full-State
Quotient} agent's actions and lowers its occupancy to $0.192$, part of the way to the
$0.071$ that an exact Bayes filter with a near-optimal policy reaches under the
same altered belief; the effect is present at every intervention site,
including after the first block, and grows with depth. In the \textsc{Reward-State Quotient} agent,
the same intervention changes fewer than $1\%$ of actions and leaves occupancy at $0.436$.
See Appendix~\ref{app:ladder-steering} for more details.

\section{Reward selects which belief factors are learned and used}
\label{sec:reward-relevance}

The previous section studied the effects of varying dynamics for a fixed reward signal. As a complementary investigation, here we study the effects of varying the reward.

\subsection{Maximizing reward in a factored environment}

\begin{figure}[t]
  \centering
  \includegraphics[width=0.93\columnwidth]{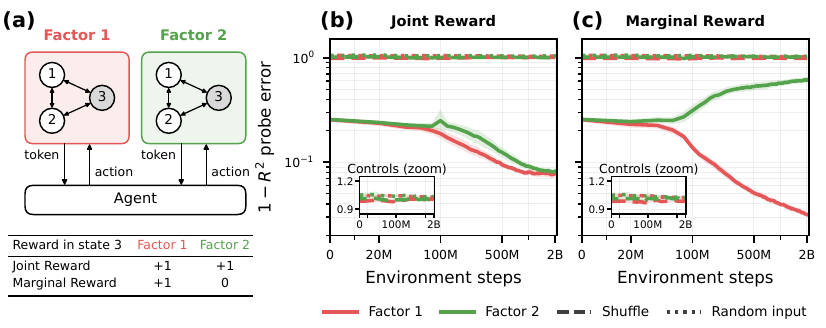}
\caption{\small\textbf{Reward determines how beliefs develop.}
\textbf{(a)} Two independent factors, each a copy of the environment in Figure~\ref{fig:ladder-results}a under \textsc{Full-State Quotient} control, send a token to the agent and receive an action. The conditions differ only in the reward for factor~2.
\textbf{(b)} Under \textsc{Joint Reward}, both factors
contribute to reward and both beliefs are refined over training.
\textbf{(c)} Under \textsc{Marginal Reward},
only the belief over factor~1 is refined.
Plots show means over 15 seeds and pointwise 95\% seed-bootstrap intervals.}
  \label{fig:reward-relevance}
\end{figure}

We investigated a factored POMDP in which the latent variable is the Cartesian product of two independent factors (Figure~\ref{fig:reward-relevance}a), where each factor is a \textsc{Full-State Quotient} (see Section~\ref{sec:reward-resolution}).
Each factor emits one of three tokens, and the pair of emissions is encoded as a single nine-valued joint token. The agent observes this token
and chooses one of nine joint actions, comprising pairs of the three per-factor actions.
We consider two conditions: \textsc{Joint Reward}, in which occupancy of state 3 gives reward for both factors, and \textsc{Marginal Reward}, in which only factor 1 contributes --- factor 2 remains partially observable and controllable, but has no effect on the agent's return.

We trained a transformer agent on each condition for 2 billion environment steps using REINFORCE across 15 seeds, and fit separate affine probes to the exact
three-state belief of each factor (see Appendix~\ref{app:reward-relevance} for design details).
Under \textsc{Joint Reward}, results show that training builds separate beliefs tracking both factors (Figure~\ref{fig:reward-relevance}b).
In contrast, training under \textsc{Marginal Reward} only leads to accurate representations for factor 1 and not for factor 2 (Figure~\ref{fig:reward-relevance}c).
This shows that learning selectively improves access to the factor that determines return, extending the results presented in~\cite{lambrechts2022beliefrnn} (see Section~\ref{sec:related-work}) and providing a reward-only counterpart to the results in Section~\ref{sec:reward-resolution}.

\subsection{Zero-shot transfer via belief steering}
\label{sec:moving-reward-steering}

We now show that beliefs can be steered to make agents perform tasks they were never trained for.
For this, we take agents trained on \textsc{Joint Reward} and modify the reward of factor~2: every 256 steps it alternates between rewarding occupancy
of state~3, as in training, and rewarding occupancy of states~1 and~2.
In this new environment the trained behavior is counterproductive half of each episode, since the agent drives factor~2 into state~3 and earns nothing for it.

We use steering to adjust the agent's beliefs for this new task. Concretely,
at each step we decode the belief from the residual stream, look up the action
that an action map computed from the transition model and the moving reward
assigns to it at that step, and steer factor 2's belief to the state in which the agent itself takes that action; factor 1 is not steered.
We compare two implementations, steering the factored beliefs (factored steering) or the joint belief (joint steering). The steering strength $\lambda$ is the only quantity tuned on the new reward, using separate episodes.

Results show that steering recovers most of the available gain.
The unsteered agents earn $0.901$ reward per step (maximum~2; uniformly random actions earn $0.602$), and the action map applied to the exact Bayesian belief earns $1.092$.
Joint steering raises the agents' reward to $1.042$ and factored steering to $0.999$, closing $74\%$ and $51\%$ of that gap, respectively.
Every one of the 15 agents improves under both targets, whereas a displacement of matched norm along a random direction has no effect ($0.899$).
The gain comes from the phases in which factor~2 is rewarded outside state~3: there, its reward rises from $0.591$ to $0.953$ under joint steering, against $0.973$ for the action map on the exact belief.
Joint steering outperforms factored steering in 14 of the 15 agents and disturbs the unsteered factor less, costing factor~1 $0.025$ reward per step against $0.050$.
Appendix~\ref{app:moving-reward-steering} presents the action map, the protocol, and the results by agent and by intervention site.

\section{Diagnosing and steering learned control through beliefs}
\label{sec:rocksample}

We finally investigated whether probing and steering remain
informative in a standard RL benchmark. We use \textsc{RockSample} \citep{smith2004hsvi}, a rover exploration task used for POMDP planning \citep{silver2010pomcp} and deep RL~\citep{nguyen2021bgn}.
In this benchmark, a rover moves among seven rocks of unknown quality,
senses them with a (distance-dependent) noisy sensor, and
collects those it judges valuable before exiting the map (Figure~\ref{fig:rocksample}a).
For details, see Appendix~\ref{app:rocksample-appendix}.

\subsection{A missing belief coordinate explains lower-return plateaus}

The reward in this benchmark depends on the quality of each rock, which the agent can only infer from its sensor readings.
Each sensing action supplies evidence about one rock, and each rock can be sensed multiple times.
We probe the agent's residual stream for the Bayesian posterior that each rock is \texttt{Good}, giving one belief coordinate per rock.
This target is updated only by the checks the agent actually performs, so it describes what the agent knows at each step.

\begin{figure}[tb]
  \centering
  \includegraphics[width=\columnwidth]{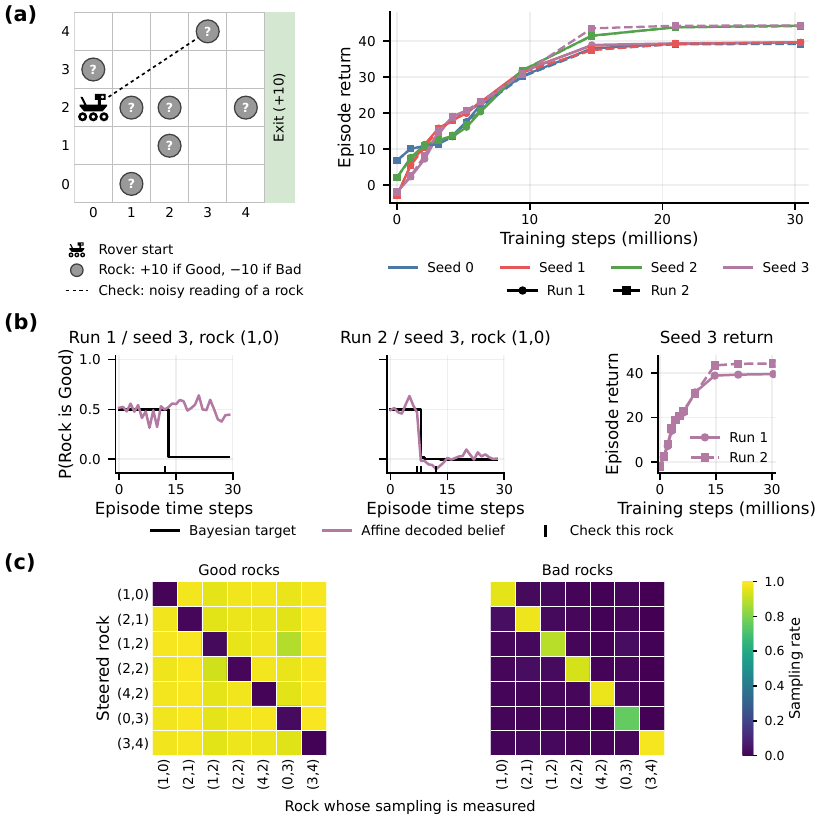}
\caption{\small\textbf{Diagnosing and steering beliefs in \textsc{RockSample}.}
\textbf{(a)} \textit{(Left)} The map: the rover checks seven rocks of hidden quality, named by their $(x,y)$ cell, samples those it judges \textsc{Good}, and exits to the east. \textit{(Right)} Episode return over training for eight agents:
three agents reach an upper plateau and five a lower one.
\textbf{(b)} The lower plateau coincides with a missing belief. \textit{(Left, middle)} Exact Bayesian belief (black) and decoded belief (color) that a rock is \textsc{Good};
tick marks show when the agent checks the rock.
\textit{(Right)} Episode return of the two runs.
\textbf{(c)} Steering one rock's belief changes whether that rock, and only that rock, is sampled. Each cell gives the fraction of episodes in which a rock (column) is sampled when the belief about one rock (row) is steered.}

  \label{fig:rocksample}
\end{figure}

We train transformer agents with PPO for 30M environment steps, in two independent runs for each of four seeds.
Results show that beliefs about rocks become more accurately decodable over training in all agents
(Appendix Figure~\ref{fig:rocksample-learning}).

The final performance on different runs clusters into two groups, whose final returns differ by about five reward units (Figure~\ref{fig:rocksample}a).
Note that runs with the same seed can end in different groups, so the differences are not explained by initialization alone.
Results show that the belief about one rock is not decodable in each of the five lower-plateau agents: the probe does worse than predicting the mean ($R^2 < 0$), while the other six rocks are decoded well (see Appendix~\ref{app:rocksample-diagnosis}).
These agents do interact with the affected rock in 83--86\% of episodes, but the
decoded belief barely responds: its change after a check is only 16--21\% of
the change in the exact belief. Their behavior matches: the five agents
essentially never sample the affected rock when it is \textsc{Good} (one sample in
more than 10{,}000 such episodes), whereas the upper-plateau agents collect
every rock in at least 97\% of the episodes in which it is \textsc{Good}.
Seed~3 illustrates this within a single initialization
(Figure~\ref{fig:rocksample}b).
In its first run, the decoded belief for the rock at $(1,0)$ stays flat while
the exact belief responds to each check, and the agent ends on the lower
plateau. In its second run, the decoded belief follows the exact one, without
loss of accuracy for the other rocks, and the agent reaches the upper plateau.

\subsection{Steering beliefs redirects behavior}
\label{sec:rocksample-steering}

We next test whether the agent ignores the rock because it fails to track its belief, or fails to track the belief because its policy never uses it.
If the policy acts on it, then changing the belief about one rock should change whether the rover collects that rock, and nothing else.

To study this, for a chosen rock we replay recorded episodes with that rock's \textsc{Good} and \textsc{Bad} sensor readings inverted (e.g. from \textsc{Good} to \textsc{Bad}), keeping the rover's positions and actions the same.
We call the replayed episode the \emph{twin} of the original.
We fit an affine map $g_i$ that takes the residual stream after the first transformer block and predicts how it differs between an episode and its twin, and we steer with $h_t' = h_t + \lambda g_i(h_t)$, a rule with the same structure as Eq.~\eqref{eq:belief-intervention}.
The edit changes only a small part of the 128-dimensional activation: at 30M steps, keeping four directions of the predicted change gives the same result, and by 330M a single direction gives most of it (Appendix~\ref{app:rocksample-steering}).

Steering reverses the fate of the chosen rock and leaves the other rocks unchanged (Figure~\ref{fig:rocksample}c).
A \textsc{Good} rock steered towards \textsc{Bad} is sampled in 1.6\% of episodes, down from 98.0\%.
This matches the rate for rocks that are actually \textsc{Bad} (1.3\%) and is far below the 18.7\% sampling under random actions. Conversely, a \textsc{Bad} rock steered towards \textsc{Good} is sampled in 92.5\% of episodes, up from 1.3\%. Sampling of the
other six rocks changes by less than one percentage point.
The belief decoded after the final layer follows: it averages 0.12 for steered \textsc{Good} rocks and 0.69 for steered \textsc{Bad} rocks, against 0.14 and 0.71 for rocks that are actually \textsc{Bad} and \textsc{Good}.
A random direction of matched norm does not make the rover collect \textsc{Bad} rocks (0.9\%), although
it reduces collection of \textsc{Good} rocks to 82.3\%.
Steering at the same site with Eq.~\eqref{eq:belief-intervention}, as in the earlier sections~\citep{balcells2026large}, moves sampling in the intended direction but less far (4.1\% and 67.3\%), although it moves the decoded belief further (to 0.05 and 1.09).
Decoding a belief needs only one direction along which it is visible, whereas writing it must reproduce every change in the activation that comes with it (Appendix~\ref{app:rocksample-pc-diag}).

Together, these results demonstrate that the agents that solve the task act on a
separate belief for each rock, held in the form the policy needs, and that this belief can be edited one rock at
a time.

\section{Discussion}
\label{sec:discussion}

This paper investigated how transformer agents trained via policy gradient methods come to represent beliefs in their internal activations, and whether the policy effectively uses these beliefs to guide behavior.
Both hypotheses were supported across the environments we studied.
In line with \textbf{H1}, training refined chiefly the belief coordinates that control requires, whether that requirement was set by the environment's dynamics
(Section~\ref{sec:emergence}) or by the reward alone (Section~\ref{sec:reward-relevance}).
In line with \textbf{H2}, writing an alternative value of a required coordinate into the residual stream shifted behavior in the direction that belief predicts.

Overall, our findings are consistent with classical results that decompose effective control under partial observability into a filter that maintains beliefs and a controller that acts on
them~\citep{aastrom1965optimal,kaelbling1998pomdp}.
That said, our results refine these ideas by demonstrating that deep learning agents carry out a version of this separation in which the state space is itself selected by learning: the environment determines how beliefs must be updated, while the reward and the available actions determine which beliefs are worth maintaining.

Importantly, probing beliefs enabled us to evaluate the capabilities of agents. For instance, a missing belief allowed us to identify the rock that a \textsc{RockSample} agent neglects.
Moreover, because the policy acts on its beliefs, editing them offers a way to control a trained agent without changing its weights.
Belief steering allowed agents to pursue objectives they were never trained on, or to selectively choose which parts of the environment the agent reacts to (e.g., whether a particular rock was collected while leaving the others unaffected).
Such edits could be of practical use, for instance, to remove unsafe capabilities or to correct a policy after a sensor is found to be faulty.

\subsection{Related work}
\label{sec:related-work}

\paragraph{Belief representations in deep learning models.}
This work employs linear probing methods used by \citet{shai2024belief,piotrowski2025constrained,shai2026transformers} to study belief representations in transformers, extending the methodology to study beliefs of reinforcement learning agents.
\cite{hennig2023emergence} used similar methods to successfully identify belief-like states in RNNs trained by TD-learning to estimate value in action-free Pavlovian tasks.
\cite{mikulik2020meta} showed that memory-based meta-learners behave like Bayes-optimal agents and can be approximately simulated by them.
\cite{lambrechts2022beliefrnn} used mutual information to identify belief representations in RNNs trained to estimate value.
While non-linear methods are in principle more powerful than linear probes, our results show that linear methods are sufficient to identify subspaces that lead to effective steering interventions.
\cite{lievanoecho2025} found belief-like representations in RNNs trained via PPO and an auxiliary loss.
These studies establish that belief-like representations can be decoded; we further evaluate whether the policy actually acts on them.

\paragraph{Ignoring irrelevant information.}
Representation learning for RL has identified several distinct reasons a latent factor can be ignored: it may be uncontrollable~\citep{efroni2021provably,lamb2022guaranteed}, irrelevant to reward~\citep{fu2021learning,zhang2020learning}, or both~\citep{wang2022denoised}. These methods add objectives or bottlenecks to discard such factors \citep{igl2019generalization,goyal2019infobot}. In trained agents, \cite{wijmans2023emergence} observed that navigation agents forget task-irrelevant detours, and \cite{lambrechts2022beliefrnn} found that recurrent Q-learning agents carry less information about irrelevant variables. In the latter, those variables were at once reward-irrelevant, dynamically decoupled and uncontrollable, so the cause could not be identified. Our results separate these factors.

\paragraph{Steering agents.}
Steering techniques have been used to edit the world model of transformers playing board games~\citep{li2023emergent,nanda2023emergent} and, in RL, to retarget a maze-solving policy \citep{mini2023understanding}.
Our steering in the smaller environments follows~\citet{balcells2026large}; in the more complex \textsc{RockSample}, where the directions that best decode a belief are not those that best control it~\citep{marks2023geometry}, we introduce twin steering (Section~\ref{sec:rocksample-steering}).
\citet{bush2025planning} show that a model-free recurrent agent in fully observable Sokoban linearly represents its own future moves, and that steering can change its route.
Our interventions are the counterpart under partial observability: they edit the agent's estimate of the hidden state, not its intended actions.

\subsection{Limitations and future work}

Steering strengths were tuned; the transfer is partial and measured against a QMDP reference~\citep{littman1995learning}, not the optimum. \textsc{RockSample} steering was tested on three agents; twin steering needs a constructible twin and writes only the flipped belief.
Our environments are deliberately small, which makes exact Bayesian targets
available, and they require little deliberate information gathering. Future
work could study settings in which agents must sacrifice immediate reward to
reduce their uncertainty~\citep{zintgraf2020varibad}, and how the RL
algorithm and actor--critic architecture affect which beliefs are learned.
Scaling up will require approximate beliefs, which have long been used to
make POMDP control tractable~\citep{rodriguez1999approxbelief}.
They could serve as probe targets where exact filters are intractable, and
comparing candidate approximations~\citep{piotrowski2025constrained} could reveal which best matches the network's representations. Methods that construct beliefs
explicitly, by decoupling belief modeling from policy
optimization~\citep{wang2023belief} or by adding predictive
objectives~\citep{kuo2025predictive}, offer a further test: whether such
agents hold fuller beliefs than reward-only agents, act on them, and adapt
faster when the reward changes.

Probe accuracy can reflect the structure of the inputs, not what a network has learned~\citep{hewitt2019designing,belinkov2022probing}: a random network preserves recent observations well enough for a linear map to recover coarse belief structure. We therefore normalize probe error within seed and checkpoint, report initialization as a baseline, and compare against history-shuffle and random-input controls. Our probes are affine, so beliefs encoded nonlinearly would be missed, and we do not show that the learned representation coincides with the belief of the quotient POMDP, as conjectured.

Finally, probing requires a candidate target specified in advance. Other
approaches recover an agent's world model from its behavior alone:
\citet{richens2025general} prove that a model of the environment can be
extracted from the policy of any agent that generalizes across multi-step
goals, and inverse rational control infers the internal model under which
observed behavior is rational~\citep{kwon2020inverse}. Others compress a
recurrent policy into a finite-state machine~\citep{koul2019learning}. Some of these
methods need no access to activations, but they do not show where the model
resides or whether the policy computes with it. Combining them with our
approach is a promising direction.

\newpage
\section*{Reproducibility statement}

Code, experiment manifests, JSON outputs, and scripts to regenerate all experiments and figures are available at \url{https://github.com/Al-does/task-dependent-belief-geometry}.

\section*{AI Disclosure}
The core ideas driving this work were generated without the use of AI.
During the preparation of this work, the authors used AI tools to assist with writing and editing, code development, and literature search.
After using these tools, the authors reviewed and edited the content as needed and take full responsibility for the content of the publication.

\newpage
\appendix
\setlength{\parskip}{4.6pt plus 1pt minus 1pt}

\section{Transducer belief states}
\label{app:Transducer belief states}

This appendix connects the transducer belief states introduced in
Section~\ref{sec:pomdp-beliefs} to the implemented probe.  To match the main text's decision-time history, it labels
the observation following $A_t$ as $O_{t+1}$ rather than $O_t$; the
corresponding operator is denoted $K^{a,o}$.

\subsection{Action-conditioned Bayesian targets}

A transducer maps actions to observations through a latent memory state
\citep{barnett2015computational,boyd2016identifying,rosas2025ai}.
We use row-vector beliefs and the decision-time history
$H_t=(O_0,A_0,\ldots,A_{t-1},O_t)$ from
Section~\ref{sec:pomdp-beliefs}.  Define the action--observation operator
\begin{equation}
  K^{a,o}_{ij}
  =\Pr(S_{t+1}=j,O_{t+1}=o\mid S_t=i,A_t=a).
  \label{eq:transducer-operator}
\end{equation}
Each $K^{a,o}$ is nonnegative and substochastic; summing over observations
recovers the transition matrix $T_a=\sum_o K^{a,o}$, with
$T_a\mathbf{1}=\mathbf{1}$.  The joint kernel permits observations to depend on
the transition itself, not only on its destination.

Let $b_t(i)=\Pr(S_t=i\mid H_t)$.  For a policy using only $H_t$ and independent
sampling randomness, $A_t$ is conditionally independent of $S_t$ given $H_t$.
The policy's action likelihood therefore cancels from Bayes' rule: executed
actions select the environmental kernel rather than providing an additional
latent-state measurement.  After action $a$ and observation $o$,
\begin{align}
  Z_t(a,o)&=b_tK^{a,o}\mathbf{1}
    =\Pr(O_{t+1}=o\mid H_t,A_t=a),\\
  b_{t+1}(j)&=\frac{\sum_i b_t(i)K^{a,o}_{ij}}{Z_t(a,o)},
  \qquad
  b_{t+1}=\frac{b_tK^{a,o}}{b_tK^{a,o}\mathbf{1}}.
  \label{eq:transducer-belief-update}
\end{align}
This requires $Z_t(a,o)>0$.  It is Eq.~8 of \citet{rosas2025ai}, transposed
into the implementation's row-vector convention and indexed so that $A_t$
precedes $O_{t+1}$.  The shared \texttt{predictive\_belief\_update} routine
evaluates precisely this normalized matrix product in double precision.

For transition-then-emission dynamics, $K^{a,o}=T_aD_o$, where
$D_o=\operatorname{diag}(\nu(o\mid i))$; this recovers
Eq.~\eqref{eq:bayes-update}.  For emission-then-transition dynamics the order is
$D_oT_a$, while edge-emitting processes use their joint operators directly.
Passive HMM filtering is the special case in which $K^{a,o}$ is independent of
$a$.  The extension therefore changes target construction, not probe capacity.

\subsection{Relation to the bidirectional mixed-state matrix}

The BDMSM of \citet{rosas2025ai} retains a joint posterior over the initial and
current latent states.  In our orientation, define
\begin{equation}
  R_t(i,j)=\Pr(S_0=i,S_t=j\mid H_t),
  \qquad R_0=\operatorname{diag}(b_0).
\end{equation}
This is the transpose of their matrix.  Their Eq.~15 becomes
\begin{equation}
  R_{t+1}
  =\frac{R_tK^{a,o}}{\mathbf{1}^{\mathsf T}R_tK^{a,o}\mathbf{1}}.
  \label{eq:bdmsm-update}
\end{equation}
The current-state marginal is $b_t=\mathbf{1}^{\mathsf T}R_t$, whereas
$R_t\mathbf{1}$ is the posterior over the initial state.  Left-multiplying
Eq.~\eqref{eq:bdmsm-update} by $\mathbf{1}^{\mathsf T}$ gives
Eq.~\eqref{eq:transducer-belief-update}.  Our probe needs only this forward
marginal and does not construct the full BDMSM or a retrodictive target.
Equivalently, along a realized history,
\begin{equation}
  b_t=
  \frac{b_0K^{a_0,o_1}\cdots K^{a_{t-1},o_t}}
       {b_0K^{a_0,o_1}\cdots K^{a_{t-1},o_t}\mathbf{1}}.
\end{equation}

\subsection{Reset, timing, and alternative targets}

The initial belief $b_0$ includes only information revealed at reset.  For a
reset emission from a prior $\mu$, this is
$b_0=\mu D_{o_0}/(\mu D_{o_0}\mathbf{1})$; if reset reveals no token, it remains
$\mu$.  There is no preceding action at reset.  Subsequent targets align with
the activation after processing the current observation and before selecting
the next action: they use the \emph{preceding executed action}, not the action
currently being predicted.  Filtering proceeds through complete episode
histories before warmup rows are excluded.  Rewards are not included in these
targets, matching their exclusion from the policy's observation history in
our experiments.

Temporal alignment is task-specific.  In the delayed passive task, the filter
after the latest visible token requires one further predictive transition to
reach the decision-time target, as specified in
Eq.~\eqref{eq:passive-predictive-belief}.  An edge-emitting operator that already
arrives at the target state must not receive an extra transition.  Experiment
adapters specify these operators and check reconstructed beliefs against
public environment diagnostics.  The exact targets use all available history
since reset, even when the network has a finite receptive field.

Alternative belief targets require their own state space, observation map,
prior, and operators.  A projection of a full posterior and a filter run on
coarsened observations need not agree.  In particular, the quotient target in
Eq.~\eqref{eq:coarse-filter-update} is updated in its own state space rather than
obtained by summing coordinates of $b_t$.  We compare targets on paired
histories with separately fitted probes and target-specific variance
normalization; a better fit establishes comparative linear accessibility, not
a unique internal Bayesian algorithm.

\subsection{Affine probe fitting and scoring}
\label{app:probe-mathematics}

Following the affine-decoding approach of \citet{shai2024belief}, let
$h_n\in\mathbb{R}^{d}$ be a frozen network activation and
$y_n\in\mathbb{R}^{k}$ its aligned belief target, both written as row vectors.
For each checkpoint and target, we fit
\begin{equation}
  (\widehat W,\widehat c)
  =\arg\min_{W,c}\left\{
    \sum_{n\in\mathcal{D}_{\mathrm{fit}}}
      \|h_nW+c-y_n\|_2^2+\lambda\|W\|_{\mathrm F}^2
  \right\},
  \qquad \widehat y_n=h_n\widehat W+\widehat c.
  \label{eq:affine-belief-probe}
\end{equation}
Here $W\in\mathbb{R}^{d\times k}$ and the intercept $c$ is unpenalized.
Unlike the original unregularized regression, our ridge implementation centers
features and targets on fitting data and solves the augmented least-squares
system with an SVD-based solver.  Beliefs supervise only this readout; the
agent receives no belief loss.  Predictions are scored without clipping or
projection onto the probability simplex.

For every seed, checkpoint, and target, let $\bar y_{\mathrm{test}}$ be the
mean target over the independent test set.  The normalized held-out error is
\begin{equation}
  1-R^2
  =\frac{\sum_{n\in\mathcal{D}_{\mathrm{test}}}
          \|\widehat y_n-y_n\|_2^2}
        {\sum_{n\in\mathcal{D}_{\mathrm{test}}}
          \|y_n-\bar y_{\mathrm{test}}\|_2^2}
  =\frac{\mathrm{MSE}}{\widehat{\operatorname{Var}}(y)}.
  \label{eq:probe-normalized-error}
\end{equation}
Both MSE and target variance are averaged over rows and coordinates; this is a
global variance-normalized score, not an unweighted average of coordinatewise
$R^2$ values.  Zero normalized error denotes exact decoding, one matches the
test-mean reference, and values above one are worse; the ratio is undefined
for a constant target.  Test-set centering defines the reporting baseline and
is not used to fit the probe.  Rollouts weight histories by their occurrence
under the evaluation policy, so changes in visitation can also change the
score.

\section{Token Prediction}
\label{app:environments}
\label{app:training}

It is important to note that minimizing cross-entropy rewards exact estimates of the next-token probability, while maximizing expected correctness requires only selecting a most probable token.  In this \textsc{Mess3} HMM, the former distribution determines the full predictive-state posterior, whereas histories with different posteriors can warrant the same optimal action.

\subsection{The Mess3 process}
\label{app:passive-mess3}

Following~\citet{shai2024belief}, we specify \textsc{Mess3} by three token-labeled
transition matrices $T^{(x)}$, one for each token $x\in\{\mathrm A,\mathrm B,
\mathrm C\}$.  In the transition-then-emission convention,
\begin{equation}
  T^{(x)}_{ij}=\Pr(X_t=x,S_t=j\mid S_{t-1}=i).
\end{equation}
Rows and columns index source and destination states 1, 2, and 3,
respectively.  The matrices, with the same numerical parameters as in
\citet{shai2024belief}, are
\begin{align}
T^{(\mathrm A)}&=
\begin{pmatrix}
0.765&0.00375&0.00375\\
0.0425&0.0675&0.00375\\
0.0425&0.00375&0.0675
\end{pmatrix},\\
T^{(\mathrm B)}&=
\begin{pmatrix}
0.0675&0.0425&0.00375\\
0.00375&0.765&0.00375\\
0.00375&0.0425&0.0675
\end{pmatrix},\\
T^{(\mathrm C)}&=
\begin{pmatrix}
0.0675&0.00375&0.0425\\
0.00375&0.0675&0.0425\\
0.00375&0.00375&0.765
\end{pmatrix}.
\end{align}
Each entry is a joint token-and-transition probability; individual
$T^{(x)}$ matrices are not row-stochastic, but their sum is.  The stationary
initial distribution is $\pi=(1/3,1/3,1/3)$.  For a row-vector belief $\eta$
over the source state, observing token $x$ gives the Bayesian filtering update
\begin{equation}
  \eta'=\frac{\eta T^{(x)}}{\eta T^{(x)}\mathbf{1}},
  \label{eq:passive-mixed-state-update}
\end{equation}
where $\mathbf{1}$ is the all-ones column vector.
Unlike the episodes used by~\citet{shai2024belief}, ours contain 512 steps, with the first episode length randomized independently across vectorized environments to reduce synchronization artifacts. We chose this implementation because it uses the same source distribution and integrates more easily into our reinforcement learning infrastructure.

\subsection{Observation timing and Bayesian target}

Let $X_t$ denote the token emitted by state $S_t$.  The agent at decision step $t$ sees $X_{t-1}$ and predicts $X_t$; the subsequent
step reveals $X_t$ and returns $r_t=\mathbf{1}\{A_t=X_t\}$.  At reset no token
has been revealed, so the input is an all-zero vector.  Subsequent inputs are
three-dimensional one-hot tokens.  Actions and rewards are not appended to
the network input, and actions do not affect the process.

For this timing convention, the probe target is
$b_t=\Pr(S_t\mid X_0,\ldots,X_{t-1})$, the predictive belief over the state
emitting the token to be guessed.  Let $\eta_t=\Pr(S_t\mid X_0,\ldots,X_t)$ be the
filtered posterior over the latent state obtained from Eq.~\eqref{eq:passive-mixed-state-update},
starting from $\eta_{-1}=\pi$.  The probe target and next-token probabilities
are then
\begin{align}
  b_t&=\eta_{t-1}\sum_{x\in\{\mathrm A,\mathrm B,\mathrm C\}}T^{(x)},
  \label{eq:passive-predictive-belief}\\
  \Pr(X_t=x\mid X_{<t})&=\eta_{t-1}T^{(x)}\mathbf{1}.
\end{align}
Thus $b_t$ is one transition ahead of the filtered belief after the same
visible history, with $b_0=\pi$ by stationarity.
The exact filter conditions on all tokens since reset, not on rewards; the
network has only a 10-observation window.  Neither agent is trained against
these beliefs.

\subsection{Shared architecture and distinct objectives}

Both runs use the same seed and the same transformer configuration.  A bias-free linear
map embeds the token input into a 64-dimensional residual stream, with learned
absolute position embeddings.  Four pre-LayerNorm causal blocks each contain
one attention head with eight-dimensional queries, keys, and values and a
256-dimensional ReLU feed-forward sublayer.  Both sublayers have residual
connections.  Linear $64\rightarrow3$ and
$64\rightarrow1$ heads produce token logits and a scalar value estimate.

Both objectives use Adam with learning rate $10^{-4}$, a configured batch size
of 32,768 sampled steps per learner, minibatches of 4,096, and six shuffled
epochs per batch.  PPO uses clipping parameter $0.2$, value-loss coefficient
$0.5$, and $\gamma=\lambda=0$, with no entropy bonus, KL penalty, or auxiliary
prediction loss.
Neither the PPO nor the cross-entropy configuration was tuned, and there are certainly better implementations depending on the metric to be maximized.
However, our hypothesis is that rich belief geometry \textit{can} arise from a reward objective alone and this example accomplishes the desired goal.

\begin{figure}[t]
  \centering
  \includegraphics[width=0.4\columnwidth]{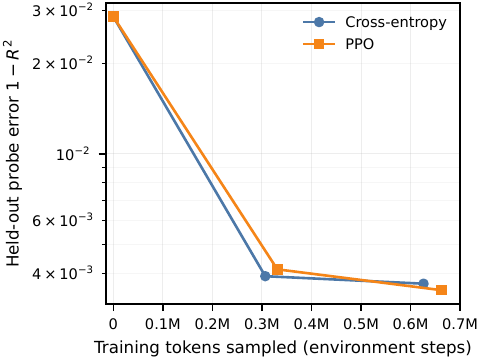}
  \caption{\textbf{Belief accessibility during passive token prediction.}
  Held-out affine belief decoding for transformers trained with cross-entropy
  and PPO, plotted against newly revealed training tokens.}
  \label{fig:token-overview}
\end{figure}

We index training by the number of sampled environment steps: each step
reveals one new token and scores one prediction. Figure~\ref{fig:token-overview} shows probe error at initialization and at checkpoints across training.

\section{Belief-Quotient Ladder experiment}
\label{app:belief-quotient-ladder}

\subsection{Environment and control requirements}

\begingroup
The baseline transition matrix is
\begin{equation}
T=\begin{pmatrix}
0.995505&0.002495&0.002000\\
0.002495&0.995505&0.002000\\
0.005000&0.005000&0.990000
\end{pmatrix}.
\label{eq:reward-transition}
\end{equation}
The probability of entering reward state 3 from either non-reward state under Noop is $u=0.002$ (so $1-u=0.998$), giving a mean non-reward dwell time of $1/u=500$ steps under repeated Noop. Together with the ambiguous emissions and action tilts, this slow-switching regime was chosen to support substantial history advantages in both nontrivial ladder conditions, at the cost of fewer reward/non-reward transitions per episode.
The six-decimal entries are exact products: $0.995505=0.998(1+0.995)/2$ and $0.002495=0.998(1-0.995)/2$. Here $0.998$ is the probability of remaining non-rewarding; conditional on this event, identity is retained with probability $0.995$ and otherwise redrawn uniformly. State 3 splits its exit probability $0.01$ equally.
The initial state distribution is uniform. With state rows 1, 2, and 3 and token columns A, B, and C, the emission matrix is
\begin{equation}
E=\begin{pmatrix}
0.1125&0.0375&0.85\\
0.0375&0.1125&0.85\\
0.01&0.01&0.98
\end{pmatrix}.
\end{equation}
States 1 and 2 emit C with probability $0.85$ and split the remaining probability between A/B in ratios $3{:}1$ and $1{:}3$, respectively: $0.1125=0.15\times0.75$ and $0.0375=0.15\times0.25$. Reward is evaluated before the action-induced transition, $r_t=\mathbf{1}[S_t=3]$. The six-dimensional policy observation contains the current token and previous executed action, not beliefs or latent states.

Noop applies $T$ unchanged. Tilt X and Tilt Y modify only the log weight of destination state 3 in each source-state row. With effect size $e=2.5$ and condition-specific direction vector $d_a$,
\begin{equation}
T_a(i,j)=
\frac{T(i,j)\exp\!\left(e\,d_a(i)\mathbf{1}[j=3]\right)}
{\sum_k T(i,k)\exp\!\left(e\,d_a(i)\mathbf{1}[k=3]\right)}.
\label{eq:reward-tilt}
\end{equation}
Thus a direction $d_a(i)$ adds $2.5d_a(i)$ to the destination-state-3 log-odds.

The Tilt X and Tilt Y direction vectors are $(+1,+1,+1)$ and $(-1,-1,-1)$
for Trivial Quotient, $(+1,+1,-1)$ and $(-1,-1,-1)$ for Reward-State
Quotient, and $(+1,-1,-1)$ and $(-1,+1,-1)$ for Full-State Quotient
(Table~\ref{tab:variants}).

\begin{table}[t]
\centering
\small
\caption{Belief-Quotient Ladder conditions.  The three action entries maximize
$\Pr(S_{t+1}=3\mid S_t=i,a)$ separately in latent states 1, 2, and 3.}
\label{tab:variants}
\begin{tabular}{@{}p{0.20\linewidth}p{0.24\linewidth}p{0.25\linewidth}p{0.21\linewidth}@{}}
\toprule
Condition & State-conditional actions in states 1 / 2 / 3 & Action partition & Candidate belief\\
\midrule
Trivial Quotient & Tilt X / Tilt X / Tilt X & $\{\{1,2,3\}\}$ & constant\\
Reward-State Quotient & Tilt X / Tilt X / Noop & $\{\{1,2\},\{3\}\}$ & two-state quotient\\
Full-State Quotient & Tilt X / Tilt Y / Noop & $\{\{1\},\{2\},\{3\}\}$ & full three-state belief\\
\bottomrule
\end{tabular}
\end{table}

Episodes contain 1,024 synchronized steps. There is no first-episode length randomization or episode de-syncing.
\endgroup

\subsection{Exact Reward-State quotient POMDP}

\begin{figure}[t]
  \centering
  \includegraphics[width=\columnwidth]{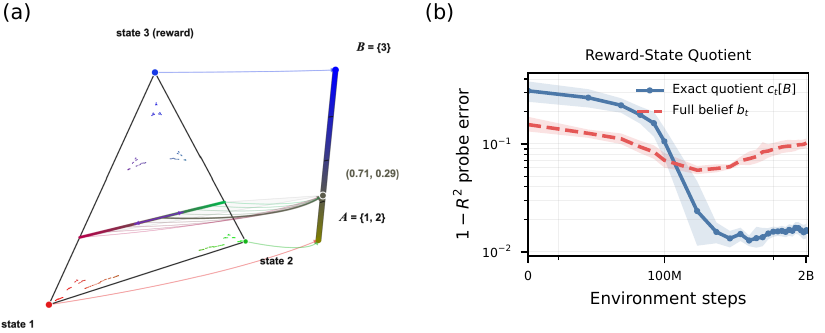}
  \caption{{\textbf{Reward-State Quotient preferentially exposes a coarse belief.}
  \textbf{(a)} The quotient map collapses the three-state belief 2-simplex to a two-class belief 1-simplex.
  \textbf{(b)} Normalized held-out affine-probe error for the exact quotient target $c_t[\mathcal B]$ (solid) versus full belief $b_t$ (dashed), for Reward-State Quotient. Lines are 15-seed means over 26 checkpoints; shading gives pointwise 95\% seed-bootstrap intervals. Each target is normalized separately and the targets have different dimensionality. The comparison restates the state-1/2 linear-accessibility result, not causal use of a quotient filter.}}
  \label{fig:coarse-filter}
\end{figure}

\begingroup
For the Reward-State Quotient agents in Figure~\ref{fig:coarse-filter}, let $\mathcal A=\{1,2\}$ and $\mathcal B=\{3\}$ and merge tokens A and B into not-C. The coarse prior is $(2/3,1/3)$. With state rows $(\mathcal A,\mathcal B)$ and observation columns (not-C, C),
\begin{equation}
\widehat E=\begin{pmatrix}0.15&0.85\\0.02&0.98\end{pmatrix}.
\end{equation}
The action-dependent quotient transitions, rounded to six decimals, are
\begin{align}
\widehat T_{\mathrm{Noop}}
&=\begin{pmatrix}0.998000&0.002000\\0.010000&0.990000\end{pmatrix},
&\widehat T_{\mathrm{Tilt\ X}}
&=\begin{pmatrix}0.976168&0.023832\\0.109572&0.890428\end{pmatrix},\\
\widehat T_{\mathrm{Tilt\ Y}}
&=\begin{pmatrix}0.999836&0.000164\\0.109572&0.890428\end{pmatrix}.
\end{align}
The fine-state source rows 1 and 2 have exactly equal transition mass into each quotient class under all three actions, and exactly equal coarsened emission probabilities (maximum numerical row-agreement differences zero).

Writing $c_t\in\Delta^1$ as the two-entry row vector
$(c_t[\mathcal A],c_t[\mathcal B])$, the quotient belief is updated recursively in its own state space via
\begin{equation}
  c_t=\operatorname{norm}\!\left[
    \left(c_{t-1}\widehat T_{a_{t-1}}\right)
    \odot \widehat E_{:,\widetilde y_t}
  \right],
  \label{eq:coarse-filter-update}
\end{equation}
where $\widehat{T}_a$ and $\widehat{E}$ are the $2\times2$ quotient
transition and emission matrices, $\widetilde{y}_t = g(y_t)$, and
$\operatorname{norm}(x) = x/\sum_i x_i$. This establishes exact controlled lumpability, an action-conditioned analogue of symmetry-induced abstract belief updating~\citep{rosas2025symmetries}.
At reset, the prior is conditioned on the first coarse
observation.  Later updates use the preceding executed action and current
coarse observation as in Eq.~\eqref{eq:coarse-filter-update}.  Complete episode prefixes are filtered before applying the probe warmup mask.
\endgroup

\subsection{Model and training}
\label{app:ladder-model-and-training}

\begingroup
The ladder transformer has 200,707 parameters: a 64-dimensional residual stream, four pre-layer-normalized blocks, one 64-dimensional attention head per block, and GELU feed-forward sublayers of width 256. Queries and keys use rotary position embeddings with base 10,000. The per-layer band includes the current position and 32 preceding positions, giving a 128-lag receptive field (129 observation positions including the current one) across four blocks. Probes read the latest post-final-layer-normalization embedding.

Training uses REINFORCE with PPO-style clipped minibatch updates; there is no learned critic. Each iteration collects 19,456 synchronized 1,024-step episodes, a batch of 19,922,944 steps. The advantage is the discounted reward-to-go ($\gamma=0.99$), standardized over the whole batch by subtracting its mean and dividing by $\max(10^{-4},\mathrm{std})$. One epoch makes 64 sequential minibatch updates, each using 304 whole episodes (311,296 steps), with PPO clip parameter $0.2$ and Adam learning rate $4.2\times10^{-4}$. The first minibatch is therefore an exact REINFORCE step; later minibatches have non-unit likelihood ratios, which the clip bounds. Sampling temperature $1.5$ is applied identically to rollout sampling and surrogate likelihoods. The entropy coefficient and exploration epsilon are both zero throughout. Probes and greedy evaluation use raw-logit argmax, unaffected by sampling temperature.

All three conditions use seeds 42--56, trained from scratch. A 2-billion-step target yields 101 full iterations and 2,012,217,344 realized steps. Initialization and each iteration boundary are retained: 102 checkpoints at 19,922,944-step intervals. Primary probe streams use 60,000 fitting and 80,000 held-out rows, a 64-step per-episode warmup, and affine ridge $10^{-6}$, without cross-validation. Appendix~\ref{app:probes} specifies controls, probe construction, and uncertainty estimates.
\endgroup

\section{Belief steering in the Belief-Quotient Ladder}
\label{app:ladder-steering}

Here, we describe how we write altered beliefs into activations, letting us determine whether there is causal use of the decoded beliefs and the degree to which agents trained under different settings quotient their beliefs.
All variants of the quotient ladder have three hidden states, one of which is rewarding.
We describe the belief by two coordinates:
the reward-state probability \(\rho_t=b_t(3)\) and the split between the two
nonreward states, \(\delta_t=b_t(1)-b_t(2)\).  Because Reward-State Quotient control depends on \(\rho_t\) alone, we expect that agent to respond to a change in \(\rho_t\) and ignore a change in \(\delta_t\).  Full-State Quotient control depends on both.

\subsection{Interventions and protocol}
\label{app:ladder-steering-protocol}

The method follows Section~\ref{sec:belief-steering}.
We used the final checkpoints of all 15 training seeds of each of the three conditions (Appendix~\ref{app:ladder-model-and-training}).
At five sites in the networks (the latest-position residual after each transformer block and after the final layer normalization), we fitted via least squares an affine decoder \(D\) from the activation to
\((b_t(1),b_t(2))\) and a separate affine map \(E\) from \((b_t(1),b_t(2))\) back to the
activation; \(b_t(3)\) follows by normalization.  Fitting and held-out scoring used
independent greedy rollouts with 12,000 retained steps each, excluding the first
eight steps of each episode.
The intervention of
Eq.~\eqref{eq:belief-intervention} was applied at one site, at every step, and
every executed action came from the steered forward pass.  A second, unsteered
pass on the same inputs was used only to count how many actions changed.

Four targets \(y_t^*\) were built from the decoded belief \(\widehat b_t\):
\begin{itemize}[leftmargin=*,itemsep=1pt,topsep=2pt]
  \item \textbf{\(\delta\) point:} keep \(\widehat b_t(3)\) and move the
  remaining mass \(1-\widehat b_t(3)\) onto whichever of states 1 and 2 has the
  lower decoded probability.
  \item \textbf{\(\delta\) mirror:} swap \(\widehat b_t(1)\) and
  \(\widehat b_t(2)\).  This also keeps \(\widehat b_t(3)\), and every target is a
  belief of a kind the agent meets on-policy.
  \item \textbf{\(\rho\) flip:} set \(b_t^*(3)=1-\widehat b_t(3)\), keeping the ratio
  \(\widehat b_t(1):\widehat b_t(2)\).
  \item \textbf{\(\rho\) point:} set \(b_t^*(3)=1\) if \(\widehat b_t(3)<\tfrac12\) and
  \(b_t^*(3)=0\) otherwise, keeping the same ratio.
\end{itemize}

Strengths were taken from the grid
\(\lambda\in\{0,0.25,0.4,0.45,0.5,0.55,0.6,0.75,0.9,1\}\).  After block 4 we
evaluated the whole grid.  For the comparison across sites we fixed, separately
for each training seed and target, the smallest \(\lambda\) that brought
reward-state occupancy to or below the random-action level after block 4 on 16
tuning episodes (evaluation seed 1042); where no strength did, we took the
strength with the lowest occupancy.  All reported numbers come from 32 new
complete 1,024-step episodes (evaluation seed 2042) with the same environment
seeds in every condition, counting every step.  Controls are the intact policy,
uniformly random actions, and a random direction orthogonal to the decoder with
the same norm as the steering shift.

As a reference for what a belief-using agent should do, we simulated the exact
Bayes filter in closed loop with a near-optimal belief-state policy (value
iteration on a belief grid, discount 0.995), evaluated at the installed belief
\((1-\lambda)b_t+\lambda b_t^*\) over 256 episodes.  This is a numerical
reference, not a certified optimum.

\subsection{The agents act on the coordinates their task requires}
\label{app:ladder-steering-results}

\begin{table}[ht]
  \centering
  \small
  \setlength{\tabcolsep}{4pt}
  \caption{\textbf{Steering dissociates the two belief coordinates.}
  Reward-state occupancy under full-strength steering (\(\lambda=1\)) after
  block 4, averaged over 15 training seeds; parentheses give the fraction of
  actions that differ from the unsteered pass.  Standard errors across training
  seeds are at most 0.006 for the Full-State and Reward-State Quotient entries.
  The Trivial Quotient \(\rho\) entries average eleven unaffected seeds with
  four in which behavior collapses (see text).  ``Reference'' is the
  exact-filter simulation with a near-optimal belief-state policy.}
  \label{tab:ladder-steering-final}
  \begin{tabular}{@{}lcccccc@{}}
    \toprule
    & \multicolumn{2}{c}{Full-State Quotient}
    & \multicolumn{2}{c}{Reward-State Quotient}
    & \multicolumn{2}{c}{Trivial Quotient} \\
    \cmidrule(lr){2-3}\cmidrule(lr){4-5}\cmidrule(l){6-7}
    Condition & Agent & Reference & Agent & Reference & Agent & Reference \\
    \midrule
    Intact policy & 0.413 & 0.407 & 0.436 & 0.436 & 0.943 & 0.936 \\
    Uniform random actions & 0.096 & -- & 0.106 & -- & 0.188 & -- \\
    \(\delta\) point & 0.186 (54\%) & 0.103 & 0.437 (0.7\%) & 0.415 & 0.943 (0\%) & 0.936 \\
    \(\delta\) mirror & 0.192 (46\%) & 0.071 & 0.436 (0.5\%) & 0.436 & 0.943 (0\%) & 0.936 \\
    \(\rho\) flip & 0.085 (44\%) & 0.173 & 0.087 (50\%) & 0.124 & 0.688 (27\%) & 0.936 \\
    \(\rho\) point & 0.060 (55\%) & 0.078 & 0.072 (66\%) & 0.077 & 0.810 (14\%) & 0.936 \\
    \bottomrule
  \end{tabular}
\end{table}

Table~\ref{tab:ladder-steering-final} gives the result at full strength.  In
the Full-State Quotient agent, \(\delta\) steering changes 46--54\% of actions and
brings reward-state occupancy from 0.413 to 0.19 (0.16--0.21 across training
seeds), against 0.096 with random actions.  The effect is selective:
the probability of choosing Noop in state 3, which depends on \(\rho_t\), stays
at 0.92--0.95 (0.93 intact).  In the Reward-State Quotient agent the same \(\delta\)
steering changes fewer than 1\% of actions (at most 2.1\% in any training seed)
and leaves occupancy at its intact value.
Steering \(\rho_t\), by contrast,
redirects both agents: 44--66\% of actions change, Noop in state 3 falls
from 0.89--0.93 to 0.51--0.57 under the \(\rho\) point target, and occupancy
drops to 0.06--0.09, at or below the reference and below the random-action
level.  The decoder-orthogonal control changes at most 5\% of actions and
leaves occupancy within 0.02 of its intact value on average.

The Trivial Quotient agents ignore \(\delta_t\) in all 15 training seeds.
\(\rho\) steering leaves eleven of them at or near their intact occupancy
(0.89--0.94).  In the remaining four the \(\rho\) flip collapses occupancy to
0.005--0.05, and the \(\rho\) point target does so in two of them.  In these
four seeds the shift is 4.6--19.5 times the mean activation norm, against at
most 0.7 in the other eleven.  The decoder-orthogonal control leaves them at
0.93--0.94, but its shift there is smaller (0.2--0.8 of the activation norm),
so we cannot say whether the collapses reflect use of \(\rho_t\) or the size
of the write.

Three qualifications apply.  First, \(\delta\) steering of the Full-State
Quotient agent is weaker than the reference predicts (0.19 against
0.07--0.10, with about half of the actions changed where the reference changes
83--90\%), and no strength on the grid brings occupancy to the random-action
level.  Steering therefore moves the belief these agents act on without
installing the target exactly.
Second, the \(\delta\) shift in the Reward-State Quotient agent is smaller than
the others, about 0.05 of the mean activation norm at \(\lambda=1\) against
0.8--1.7 for the remaining shifts, because its fitted map \(E\) is smaller.
Scaling the \(\delta\) shift up to the norm of the \(\rho\) flip shift requires
\(\lambda\approx6\)--\(45\), far outside the simplex, and then lowers occupancy
from 0.44 to 0.33 on average, whereas a random decoder-orthogonal direction of
comparable norm has no effect.  The \(\delta\) direction is thus not perfectly
orthogonal to this agent's control;
the null result concerns valid changes of belief, not arbitrary
pushes of equal size.
Third, because state 3 emits A and B with probability 0.01 each, a policy that
reads the full belief is not exactly insensitive to \(\delta_t\) under
Reward-State Quotient control: the reference predicts that the \(\delta\) point
target changes 14\% of actions and lowers occupancy from 0.436 to 0.415, while
the mirror target has no effect by symmetry.  The agents show almost no effect
under either target, as would a policy that reads only the quotient belief of
Eq.~\eqref{eq:coarse-filter-update}.

\begin{table}[ht]
  \centering
  \small
  \setlength{\tabcolsep}{3pt}
  \caption{\textbf{Steering by intervention site.}  Reward-state occupancy
  (mean \(\pm\) standard error across 15 training seeds) with the strength
  selected after block 4 and reused at every site: \(\lambda=0.5\)--\(1\)
  (\(\delta\) targets and Reward-State \(\rho\) targets) and
  \(0.9\)--\(1\) (Full-State \(\rho\) targets).  Intact occupancy is 0.413
  (Full-State) and 0.436 (Reward-State); random actions give 0.096 and 0.106.
  The Reward-State Quotient \(\delta\) targets are omitted because no strength
  lowered occupancy (see text).}
  \label{tab:ladder-steering-sites}
  \begin{tabular}{@{}llccccc@{}}
    \toprule
    Agent & Target & Block 1 & Block 2 & Block 3 & Block 4 & Final norm \\
    \midrule
    Full-State & \(\delta\) point
      & \(0.295\pm0.010\) & \(0.230\pm0.007\) & \(0.199\pm0.004\)
      & \(0.187\pm0.003\) & \(0.186\pm0.004\) \\
    Full-State & \(\delta\) mirror
      & \(0.344\pm0.011\) & \(0.267\pm0.018\) & \(0.209\pm0.008\)
      & \(0.195\pm0.005\) & \(0.196\pm0.004\) \\
    Full-State & \(\rho\) flip
      & \(0.161\pm0.008\) & \(0.095\pm0.006\) & \(0.090\pm0.006\)
      & \(0.086\pm0.003\) & \(0.087\pm0.003\) \\
    Full-State & \(\rho\) point
      & \(0.138\pm0.007\) & \(0.072\pm0.004\) & \(0.065\pm0.002\)
      & \(0.064\pm0.002\) & \(0.065\pm0.002\) \\
    Reward-State & \(\rho\) flip
      & \(0.181\pm0.008\) & \(0.119\pm0.008\) & \(0.107\pm0.008\)
      & \(0.093\pm0.005\) & \(0.091\pm0.004\) \\
    Reward-State & \(\rho\) point
      & \(0.206\pm0.012\) & \(0.111\pm0.007\) & \(0.094\pm0.006\)
      & \(0.083\pm0.003\) & \(0.085\pm0.006\) \\
    \bottomrule
  \end{tabular}
\end{table}

Table~\ref{tab:ladder-steering-sites} shows that the effect is not confined to
the last layer, and that it builds with depth.  In the Full-State Quotient
agent, \(\delta\) steering lowers occupancy at every site, including after the
first block, where the shift must pass through three further blocks
(0.30--0.34, against 0.41 intact), and levels off by block 3.
\(\rho\) steering brings occupancy to about the random-action level by block 3
in both agents, and removes more than half of the intact occupancy after
block 1.  Probe quality follows the same order, with \(\delta_t\) least
decodable after block 1.  In the Reward-State Quotient agent, \(\delta\)
steering leaves occupancy at 0.43--0.44 at every site, with one exception: in
one training seed the mirror write after block 1 is 13 times the activation
norm and occupancy falls to 0.02.

\section{Reward Relevance experiment}
\label{app:reward-relevance}

\subsection{Factored environment and reward manipulation}
\label{app:reward-relevance-environment}

The environment is the Cartesian product of two independent copies of the
Full-State Quotient factor from Appendix~\ref{app:belief-quotient-ladder}.
Each factor has the transition matrix in Eq.~\eqref{eq:reward-transition}, the
same three-token emission channel, and the same action-dependent transitions
defined by Eq.~\eqref{eq:reward-tilt}.  The joint latent state
\((S_t^{(1)},S_t^{(2)})\) therefore has nine values.  The initial distribution
is the product of two uniform distributions, emissions are conditionally
independent across factors, and each joint transition is the Kronecker product
of the selected per-factor transition matrices.

The action space contains all nine ordered pairs of Noop, Tilt X, and Tilt Y.
Thus each factor retains the Full-State Quotient action map: Tilt X is optimal
in state 1, Tilt Y in state 2, and Noop in state 3.  The policy observation is
an 18-dimensional vector containing a one-hot encoding of the current
nine-valued joint token followed by a one-hot encoding of the preceding
nine-valued joint action.

The two conditions differ only in the pre-transition occupancy reward:
\begin{align}
r_t^{\mathrm{Joint\ Reward}}
  &=\mathbf{1}[S_t^{(1)}=3]+\mathbf{1}[S_t^{(2)}=3],
  \label{eq:joint-reward}\\
r_t^{\mathrm{Marginal\ Reward}}
  &=\mathbf{1}[S_t^{(1)}=3].
\end{align}
Consequently, the Marginal Reward condition admits an exact task-sufficient
quotient that discards the second factor and retains only the three-state
belief of factor 1.  Joint Reward instead requires control of both factors.
The episodes contain 1,024 synchronized steps without first-episode randomization or desynchronization.

\subsection{Model and optimization}

{Both conditions use the architecture and training recipe of Appendix~\ref{app:ladder-model-and-training}, with 18 observation dimensions, nine joint actions, and exactly 201,865 parameters. Probes read the residual after the fourth transformer block and before the final layer normalization. Each condition has 15 independent seeds (42--56), trained with REINFORCE with PPO-style clipped minibatch updates and no learned critic, temperature $1.5$ in rollout sampling and likelihoods, no entropy bonus, and no epsilon-greedy exploration. The 2-billion-step target yields 2,012,217,344 realized steps and 102 archived checkpoints.}

\subsection{Belief probes, controls, and aggregation}

\begingroup
At all 102 checkpoints, independent greedy fit and test streams supply 60,000 and 80,000 scored rows, respectively, after excluding the first 64 steps of each complete 1,024-step episode. This uses 63 fit episodes and 84 test episodes, truncating retained rows to the requested counts. Separate affine ridge probes with penalty $10^{-6}$ target the two exact filtered three-state factor marginals; no cross-validation selects the primary fit. The joint nine-state belief is an additional diagnostic. Targets use full episode prefixes before warmup masking.
\endgroup

For each seed, checkpoint, and factor, the reported error is
\begin{equation}
1-R^2=
\frac{\mathrm{MSE}(\widehat b_t^{(k)},b_t^{(k)})}
{\widehat{\operatorname{Var}}(b_t^{(k)})}.
\end{equation}

Figure~\ref{fig:reward-relevance} shows checkpoint steps shared by all
15 seeds within each condition.  Lines are
arithmetic means of the per-seed normalized errors.  Pointwise 95\% intervals
use 50,000 percentile-bootstrap resamples of complete seed trajectories, with
the same resampled indices for both factor targets.  The reported factor
contrast is
\((1-R^2)_{\mathrm{factor\ 2}}-(1-R^2)_{\mathrm{factor\ 1}}\) within seed and
checkpoint before aggregation.

\begingroup
Frozen-network shuffle and random-input controls are evaluated at 26 checkpoint indices: 0--4, every fifth index through 100, and final index 101. They use independent 20,000-row fit and test streams, excluding the first 128 decisions of each episode after processing complete prefixes. Shuffling permutes paired current-token/previous-action inputs within episodes while preserving reset rows; random inputs are sampled with replacement from separate empirical reset/non-reset pools. Both retain the original unmodified exact factor-belief targets. Unlike primary ridge probes, controls use five-fold cross-validation with entire episodes assigned to folds over relative SVD cutoffs $\{10^{-12},10^{-8},10^{-4},10^{-2}\}$, selected by sample-weighted training MSE and refitted on all fit rows; test rows never select the cutoff. They are descriptive off-distribution accessibility checks, not calibrated permutation tests or causal interventions.
\endgroup

\begingroup
\subsection{Zero-shot transfer to a moving reward by belief steering}
\label{app:moving-reward-steering}

\paragraph{Agents.}
The agents of Section~\ref{sec:moving-reward-steering} are the Joint Reward
agents of Section~\ref{sec:reward-relevance}, trained in the two-factor product of the
Belief-Quotient Ladder environment (Appendix~\ref{app:belief-quotient-ladder}).
Each factor has that
environment's transitions and emissions under Full-State Quotient control, and the joint
states, tokens, actions and policy observation are built as in
Appendix~\ref{app:reward-relevance-environment}.  The agents use the
architecture and training recipe of Appendix~\ref{app:ladder-model-and-training} and were trained
on the Joint Reward of Eq.~\eqref{eq:joint-reward} for
\(2\times10^{9}\) steps, sampling actions at temperature 1.5, with no
entropy bonus and without \(\epsilon\)-greedy exploration.  We use the final
checkpoints of the 15 agents with training seeds 42--56.  No weight is changed
after training.  Under the greedy policy the intact agents hold each factor in
state 3 on about 0.40 of steps, which predicts a moving reward near 0.90.

\paragraph{New task.}
The transfer task keeps the environment and replaces the reward by
\begin{equation}
  r_t^{\mathrm{mov}}
  =\mathbf{1}[S_t^{(1)}=3]
  +\begin{cases}
    \mathbf{1}[S_t^{(2)}=3], & \lfloor t/256\rfloor \text{ even},\\
    \mathbf{1}[S_t^{(2)}\neq3], & \lfloor t/256\rfloor \text{ odd},
  \end{cases}
  \label{eq:moving-reward}
\end{equation}
for steps \(t=0,\dots,1023\) of the episode, a pre-transition occupancy reward
like the training reward, with maximum 2.  The factor-1 term is the training
reward; the factor-2 term is the training reward in steps 0--255 and
512--767 and its complement in steps 256--511 and 768--1023.
It was never presented during training.  The policy observation contains only
the current token and the preceding action, so the agents' inputs are
distributed exactly as in training and nothing they receive reveals that the
reward has changed or which phase the episode is in.

\paragraph{Action map.}
The controller that sets the steering target is given the transition matrices
\(T_a\) and the reward of Eq.~\eqref{eq:moving-reward}, including its schedule.  From them it computes
action values for the fully observed problem by backward induction over the
1,024-step episode,
\begin{equation}
  Q_t(s,a)=r_t^{\mathrm{mov}}(s)
  +\gamma\sum_{s'}T_a(s,s')\max_{a'}Q_{t+1}(s',a'),
  \label{eq:moving-qmdp}
\end{equation}
with \(\gamma=0.99\) and \(Q_t\equiv0\) after the last step, where \(s\) ranges over the nine joint states and \(a\)
over the nine joint actions.  A joint belief \(b\) is mapped at step \(t\) to
\(a^*(b,t)=\arg\max_a\sum_s b(s)\,Q_t(s,a)\).  This is the QMDP
approximation~\citep{littman1995learning}: it scores each action as if the
state were revealed after one step, so it is a numerical reference and not the
optimum of the partially observed problem.
Table~\ref{tab:moving-action-map} shows the map at known states.  Because the
reward is a sum over factors, the action for each factor depends only on its
own state.  Factor 1 follows its training action map at every step.  Factor 2
follows its training action map while it is rewarded in state 3 and the
reverse of it while it is rewarded outside state 3, and it switches before
each change of the reward: 16 steps before the reward returns to state 3
and 6 steps before the reward leaves it.
We also tested a next-step map that maximizes the expected reward of the
following state.

\begin{table}[ht]
  \centering
  \small
  \caption{\textbf{The moving-reward action map at known states.}  Action that
  Eq.~\eqref{eq:moving-qmdp} assigns to factor 2, given its own state and
  the step of the episode; it does not depend on the state of factor 1.  The
  first action column is the action map of the training task, which factor 1
  follows at every step.  In the last cell the two tilts have equal value.
  At the last step every action has equal value.}
  \label{tab:moving-action-map}
  \begin{tabular}{@{}ccc@{}}
    \toprule
    & \multicolumn{2}{c}{Steps} \\
    \cmidrule(l){2-3}
    Own state & 0--249 and 496--761 & 250--495 and 762--1022 \\
    \midrule
    1 & Tilt X & Tilt Y \\
    2 & Tilt Y & Tilt X \\
    3 & Noop & Tilt X or Tilt Y \\
    \bottomrule
  \end{tabular}
\end{table}

\paragraph{Steering target.}
At each step the controller reads only the agent's decoded belief and the step
of the episode.  Factored
steering decodes the two factor beliefs (four coordinates) and takes their
product as the joint belief; joint steering decodes the joint belief (eight of
the nine probabilities).  The joint belief selects a joint action
\(a^*=(a^{(1)},a^{(2)})\).  The target for factor 2 is then a point mass
on the anchor state of \(a^{(2)}\), the state in which the intact agent takes
that action most often on the fitting rollout.  In both factors of all 15
agents the anchors are state 1 for Tilt X, state 2 for Tilt Y and state 3 for
Noop.  Factor 1 is not steered: the factored target \(y_t^*\) keeps the
decoded belief of factor 1 and replaces that of factor 2 by the point mass,
and the joint target is the product of the decoded factor-1 belief and the
point mass.  Factor 2 is steered at every step with Eq.~\eqref{eq:belief-intervention}, and every
executed action comes from the steered forward pass.  Steering can therefore
elicit only actions that the agent already takes in some state; the moving task is new in which action is taken when.

\paragraph{Protocol.}
For each agent and each of five sites (the latest-position residual after each
transformer block and after the final layer normalization) we fitted \(D\) and
\(E\) by least squares on 60,000 steps of greedy unsteered rollout, excluding
the first 64 steps of each episode, and scored \(D\) on 80,000 independent
steps.  The strength \(\lambda\) was chosen for each agent and target after
block 4 as the smallest value in
\(\{0,0.25,0.5,0.75,0.8,0.85,0.9,0.95,1,1.25,1.5,2,3\}\) that maximized
moving reward on 64 tuning episodes (evaluation seed 1042), and was reused at every
site.  All reported numbers come from 256 new complete 1,024-step episodes
(evaluation seed 2042) with the same environment seeds in every condition,
greedy actions, and every step counted.  Controls are the intact policy,
uniformly random joint actions, a random direction orthogonal to the decoder
with the norm of the steering shift at each step, and the action map applied
to the exact Bayesian belief in place of an agent.

\begin{table}[ht]
  \centering
  \small
  \setlength{\tabcolsep}{4pt}
  \caption{\textbf{Moving-reward transfer by agent.}  Moving reward per step after block 4
  with the selected strength \(\lambda\), the matched random-direction control
  for each target, and the held-out \(R^2\) of each decoder.  Uniformly random
  actions earn 0.602 and the action map on the exact belief earns 1.092; neither
  involves an agent.}
  \label{tab:moving-steering-agents}
  \begin{tabular}{@{}lccccccccc@{}}
    \toprule
    & & \multicolumn{2}{c}{Factored} & \multicolumn{2}{c}{Joint}
    & \multicolumn{2}{c}{Random direction} & \multicolumn{2}{c}{Probe \(R^2\)} \\
    \cmidrule(lr){3-4}\cmidrule(lr){5-6}\cmidrule(lr){7-8}\cmidrule(l){9-10}
    Agent & Intact & Reward & \(\lambda\) & Reward & \(\lambda\)
          & Factored & Joint & Factored & Joint \\
    \midrule
    Seed 42 & 0.883 & 0.989 & 1 & 1.035 & 1.25 & 0.890 & 0.899 & 0.90 & 0.85 \\
    Seed 43 & 0.903 & 1.005 & 0.9 & 1.038 & 1.5 & 0.908 & 0.912 & 0.91 & 0.86 \\
    Seed 44 & 0.901 & 0.992 & 1.25 & 1.031 & 2 & 0.916 & 0.922 & 0.91 & 0.87 \\
    Seed 45 & 0.899 & 1.039 & 1 & 1.069 & 0.95 & 0.898 & 0.896 & 0.91 & 0.87 \\
    Seed 46 & 0.904 & 1.000 & 0.95 & 1.031 & 2 & 0.907 & 0.887 & 0.92 & 0.88 \\
    Seed 47 & 0.904 & 1.003 & 1.25 & 1.069 & 1.5 & 0.902 & 0.900 & 0.92 & 0.88 \\
    Seed 48 & 0.905 & 0.996 & 0.85 & 1.061 & 0.9 & 0.912 & 0.903 & 0.92 & 0.88 \\
    Seed 49 & 0.904 & 0.990 & 0.9 & 1.042 & 1.5 & 0.910 & 0.918 & 0.90 & 0.86 \\
    Seed 50 & 0.919 & 0.999 & 1 & 1.067 & 1.5 & 0.925 & 0.915 & 0.91 & 0.88 \\
    Seed 51 & 0.908 & 0.997 & 0.8 & 1.062 & 1.5 & 0.915 & 0.896 & 0.92 & 0.88 \\
    Seed 52 & 0.892 & 0.992 & 0.8 & 1.028 & 3 & 0.884 & 0.877 & 0.93 & 0.90 \\
    Seed 53 & 0.894 & 0.991 & 0.95 & 1.034 & 0.95 & 0.929 & 0.937 & 0.91 & 0.86 \\
    Seed 54 & 0.907 & 0.986 & 0.9 & 1.035 & 1.25 & 0.920 & 0.919 & 0.92 & 0.88 \\
    Seed 55 & 0.888 & 1.012 & 1.25 & 0.996 & 3 & 0.879 & 0.778 & 0.89 & 0.84 \\
    Seed 56 & 0.901 & 0.988 & 1.25 & 1.032 & 1.25 & 0.917 & 0.920 & 0.90 & 0.86 \\
    \midrule
    Mean & 0.901 & 0.999 & & 1.042 & & 0.908 & 0.899 & & \\
    \bottomrule
  \end{tabular}
\end{table}

\paragraph{Results.}
Table~\ref{tab:moving-steering-agents} gives the 15 agents separately.  Factored
steering raises moving reward by 0.079--0.140, in each agent more than four
times the standard error of the difference computed from the two conditions'
episode standard errors.  Joint steering raises it by
0.108--0.170, in each agent more than six such standard errors, and exceeds
factored steering in 14 of the 15 agents.  The random-direction
control stays within 0.043 of the intact policy in every agent and target but one:
for seed 55 the joint control, at the largest strength of the grid
(\(\lambda=3\)), lowers reward by 0.110.  Averaged over
agents, factored steering recovers 51\% and joint steering 74\% of the gap
between the intact policy and the action map on the exact belief.  Across the
15 agents the standard deviation of reward is 0.009 for the intact policy,
0.013 under factored steering and 0.020 under joint steering.

The gain comes from the phases in which factor 2 is rewarded outside state 3.
There its reward rises from 0.591 for the intact agents to 0.914 under
factored steering and 0.953 under joint steering, against 0.973 for the action
map on the exact belief.  In the other phases it falls slightly, from 0.405
to 0.378 and 0.375 (0.382 on the exact belief).  Although factor 1 is not steered, its reward falls from 0.403 to
0.353 under factored steering and to 0.378 under joint steering, against 0.414
for the action map on the exact belief.

The improvement reflects greater agreement with the action map. The intact agents take the action that the map assigns to the exact belief on 0.89 of steps for factor 1 and 0.45 for factor 2, and random actions on 0.33.  Factored steering changes 37\% of factor 2's actions and raises its agreement to 0.66; joint steering changes 49\% and reaches 0.74.  The unsteered factor 1 changes 14\% and 10\% of its actions, and its agreement falls to 0.73 and 0.82.

\begin{table}[ht]
  \centering
  \small
  \setlength{\tabcolsep}{4pt}
  \caption{\textbf{Moving-reward transfer by intervention site.}  Moving reward per step
  (mean and range over the 15 agents) with the strength selected after block
  4, and the range of held-out decoder \(R^2\) at each site.  The intact policy
  earns 0.901.  Episode standard errors are at most 0.013.}
  \label{tab:moving-steering-sites}
  \begin{tabular}{@{}lcccccc@{}}
    \toprule
    & \multicolumn{2}{c}{Factored} & \multicolumn{2}{c}{Joint}
    & \multicolumn{2}{c}{Probe \(R^2\)} \\
    \cmidrule(lr){2-3}\cmidrule(lr){4-5}\cmidrule(l){6-7}
    Site & Mean & Range & Mean & Range & Factored & Joint \\
    \midrule
    Block 1 & 0.998 & 0.967--1.026 & 1.000 & 0.942--1.036 & 0.80--0.88 & 0.72--0.81 \\
    Block 2 & 1.026 & 0.990--1.064 & 1.037 & 0.968--1.073 & 0.88--0.92 & 0.81--0.87 \\
    Block 3 & 1.018 & 0.989--1.041 & 1.044 & 0.999--1.068 & 0.89--0.93 & 0.84--0.89 \\
    Block 4 & 0.999 & 0.986--1.039 & 1.042 & 0.996--1.069 & 0.89--0.93 & 0.84--0.90 \\
    Final norm & 1.019 & 0.993--1.052 & 1.043 & 0.991--1.060 & 0.87--0.92 & 0.81--0.87 \\
    \bottomrule
  \end{tabular}
\end{table}

Table~\ref{tab:moving-steering-sites} shows that both targets help at every
site and in every agent.  Factored steering earns 0.998--1.026 on average
across sites without a consistent trend with depth, while probe quality rises
up to block 4.  Joint steering matches it after block 1 (1.000 against 0.998)
and is ahead at every later site (1.037--1.044), although its decoder is fitted
less well at every site.  Only factor 2 is steered, so the joint target need
not carry more information than the factored one; however, because the joint belief includes cross-factor interaction terms, it writes the
target belief of factor 2 conditionally on the decoded belief of factor 1, and it
costs factor 1 half as much reward.

The selected strengths lie between 0.8 and 1.25 for factored steering and
between 0.9 and 3 for joint steering, and tuning reward is nearly flat across
that range.  On the tuning episodes a fixed \(\lambda=1\) gives
factored steering a mean of 1.001 and joint steering 1.041, against 1.013 and
1.054 at the selected strengths and 0.886 without steering.  The
choice of map matters little.  On the exact belief the
next-step map earns 1.088, against 1.092 for the long-run map of
Eq.~\eqref{eq:moving-qmdp}, and steered agents reach 0.993 (factored) and
1.037 (joint) with it.
\endgroup

\section{Probe construction and statistical reporting}
\label{app:probes}

For the passive and Belief-Quotient Ladder experiments, at each retained
checkpoint the frozen policy produces independent
probe-fitting and probe-test rollouts under greedy action selection.  An affine
ridge probe with penalty $10^{-6}$ maps the post-final-layer-normalization
residual at the most recent position to its target.  Exact beliefs are advanced
recursively using every realized preceding-action/current-observation pair and
are independently checked against environment diagnostics.  Reward Relevance
uses the separately specified probe protocol in
Appendix~\ref{app:reward-relevance}.

\begingroup
The Belief-Quotient Ladder primary full-belief, scalar, and quotient-filter probes use 60,000 fitting rows and 80,000 independent held-out rows, from 63 and 84 complete 1,024-step greedy episodes, respectively, truncated after warmup masking. The first 64 steps of each episode are excluded from fitting and scoring, but complete prefixes are filtered. Separate affine ridge probes with penalty $10^{-6}$, without cross-validation, use paired histories for the full and coarse targets.

Full-belief curves include all 102 checkpoints, while the $\rho$, $\delta$, $c[\mathcal B]$, and frozen-control curves use indices 0--4, every fifth index through 100, and final index 101. The full-belief versus quotient comparison uses paired full-belief scores at those same 26 checkpoints.
\endgroup

The frozen-history controls instead use independent 20,000-row fitting and test streams and exclude the first 128
steps, matching the transformer's effective receptive field.  The shuffle
control permutes complete current-token/previous-action pairs within each
episode while keeping reset rows fixed.  The random-input control samples valid
pairs from separate empirical pools.  Both retain the original rollout's
time-indexed belief as the probe target, so they are descriptive
out-of-distribution controls rather than calibrated permutation tests or causal
interventions.

{For the frozen controls, coefficients use five-whole-episode-fold relative-SVD-cutoff cross-validation described in Appendix~\ref{app:reward-relevance}, not the primary ridge fit. Controls retain original unmodified targets.}

For every seed, checkpoint, and target, the reported normalized held-out error
is
\begin{equation}
  1-R^2=\frac{\mathrm{MSE}}{\widehat{\operatorname{Var}}(y)}.
\end{equation}
Normalization precedes aggregation.  The ladder figures show arithmetic means
over 15 independent training seeds and pointwise 95\% percentile intervals
from 50,000 bootstrap resamples of complete seed trajectories.  The same
resampled seed indices are used for targets compared within a panel.  These are
pointwise intervals, not simultaneous confidence bands.

\begingroup
\section{Belief decoding within greedy-action classes}
\label{app:within-class}

A policy that acts well must carry the decision region that $b_t$ occupies,
so part of any global probe score is implied by behavior alone.  This
appendix separates that part from the position of $b_t$ inside a region, and
separates what training adds from what the initialized network already
provides.

\subsection{Within-class score and matched initialization}
\label{app:within-class-protocol}

Let $c_n\in\{\text{Noop},\text{Tilt X},\text{Tilt Y}\}$ be the greedy action
of the trained policy at held-out row $n$, and let $\bar y_c$ be the mean
target over the held-out rows of class $c$.  The held-out target variance
splits exactly into a between-class and a within-class part,
\begin{equation}
  \sum_{n}\|y_n-\bar y_{\mathrm{test}}\|_2^2
  =\sum_{c}N_c\|\bar y_c-\bar y_{\mathrm{test}}\|_2^2
  +\sum_{c}\sum_{n:c_n=c}\|y_n-\bar y_c\|_2^2 ,
  \label{eq:within-class-variance}
\end{equation}
and we report the first term's fraction of the total as the
\emph{between-class share}: the global $R^2$ of a predictor that knows only
the action class.  For the within-class score we refit the affine probe of
Eq.~\eqref{eq:affine-belief-probe} separately on the fitting rows of each
class, and normalize by the within-class variance only,
\begin{equation}
  R^2_{\mathrm{within}}
  =1-\frac{\sum_{c}\sum_{n:c_n=c}\|\widehat y^{(c)}_n-y_n\|_2^2}
          {\sum_{c}\sum_{n:c_n=c}\|y_n-\bar y_c\|_2^2}.
  \label{eq:within-class-r2}
\end{equation}
A predictor that knows only the action class scores zero, so
$R^2_{\mathrm{within}}$ measures how well the residual stream locates $b_t$
\emph{inside} a region of constant action.

To isolate the effect of training we use a \emph{matched initialization}.
The token and previous-action streams generated by the trained policy are
replayed through the step-0 network of the same seed.  Targets, classes,
fitting and test rows are then identical for the two networks, which differ
only in their parameters.  Probing the initialized network on its own
rollouts would also change which histories are visited.

\subsection{Environment and agents}
\label{app:within-class-agents}

We run the test on the Belief-Quotient Ladder agents of
Section~\ref{sec:reward-resolution}: the environment of
Appendix~\ref{app:belief-quotient-ladder} and the 15 seeds per condition of
Appendix~\ref{app:ladder-model-and-training}, at their final checkpoints
($2.0\times10^{9}$ steps).  In this environment the hidden state changes
slowly (under Noop, states 1 and 2 persist with probability $0.9955$ and
state 3 with $0.99$) and a single token is weakly informative (states 1 and
2 emit C with probability $0.85$).  Evidence about the hidden state
therefore accumulates over many steps, and less of the belief is available
to an untrained network reading a bounded window.
Probes follow Appendix~\ref{app:probes}: 60{,}000 fitting and 80{,}000
held-out rows under greedy action selection, a 64-step warmup, ridge penalty
$10^{-6}$, and the post-final-layer-normalization residual.  The greedy
policy takes Noop on $60\%$ and Tilt X on $40\%$ of held-out steps under
\textsc{Reward-State Quotient}; Noop, Tilt X and Tilt Y on $65\%$, $17\%$
and $18\%$ under \textsc{Full-State Quotient}; and a single action under
\textsc{Trivial Quotient} in every seed.

\subsection{Results}

We probe three targets.  The full belief is
$b_t=(b_t(1),b_t(2),b_t(3))$ with $b_t(i)=\Pr(S_t=i\mid H_t)$.  The scalar
$\rho_t=b_t(3)$ is the probability of state 3, the only rewarding state.  The
scalar $\delta_t=b_t(1)-b_t(2)$ says which of the two non-rewarding states is
more likely.  The two scalars together determine $b_t$.  Under
\textsc{Full-State Quotient} states 1, 2 and 3 call for different actions,
so both scalars matter for control.  Under \textsc{Reward-State Quotient}
states 1 and 2 call for the same action, so only $\rho_t$ does.

\paragraph{Action regions do not account for the decoded belief.}
The action class explains $56\%$ of the held-out belief variance under
\textsc{Full-State Quotient} and $38\%$ under \textsc{Reward-State Quotient}
(Table~\ref{tab:within-class}).  The remainder lies inside regions of
constant action, and an affine probe of the trained network recovers most of
it.

\begin{table}[!ht]
\centering
\small
\caption{\textbf{Within-class belief accessibility.}  Held-out
$R^2_{\mathrm{within}}$ of Eq.~\eqref{eq:within-class-r2} for the full belief
$b_t$, the reward-state probability $\rho_t$ and the split $\delta_t$ between
states 1 and 2.  Entries are means over 15 training seeds; brackets are 95\%
intervals from 10{,}000 paired resamples of whole seeds.  ``Seeds'' counts
seeds in which the trained network exceeds its matched initialization.
\textsc{Trivial Quotient} has one action class, so its rows are global scores
and are not a within-class test.}
\label{tab:within-class}
\begin{tabular}{@{}llccccc@{}}
\toprule
Condition & Target & \shortstack{Between-class\\share} & \shortstack{Matched\\init.} & Trained & Trained $-$ init. & Seeds\\
\midrule
Full-State    & $b_t$      & 0.56 & 0.840 & 0.951 & $+0.111$ [$+0.104$, $+0.119$] & 15/15\\
              & $\rho_t$   &      & 0.860 & 0.967 & $+0.108$ [$+0.099$, $+0.116$] & 15/15\\
              & $\delta_t$ &      & 0.796 & 0.916 & $+0.120$ [$+0.111$, $+0.128$] & 15/15\\
\midrule
Reward-State  & $b_t$      & 0.38 & 0.885 & 0.865 & $-0.021$ [$-0.038$, $-0.004$] & 4/15\\
              & $\rho_t$   &      & 0.902 & 0.968 & $+0.066$ [$+0.056$, $+0.077$] & 15/15\\
              & $\delta_t$ &      & 0.875 & 0.798 & $-0.077$ [$-0.099$, $-0.055$] & 0/15\\
\midrule
Trivial       & $b_t$      & 0    & 0.807 & 0.861 & $+0.054$ [$+0.037$, $+0.070$] & 13/15\\
              & $\rho_t$   &      & 0.832 & 0.888 & $+0.055$ [$+0.040$, $+0.069$] & 14/15\\
              & $\delta_t$ &      & 0.697 & 0.749 & $+0.052$ [$+0.019$, $+0.089$] & 13/15\\
\bottomrule
\end{tabular}
\end{table}

\paragraph{Where control needs the full belief, training refines it inside every region.}
Under \textsc{Full-State Quotient}, $R^2_{\mathrm{within}}$ for $b_t$ rises
from $0.840$ at matched initialization to $0.951$, a $3.3$-fold reduction in
residual error, in all 15 seeds.  The gain holds in each action class
separately (Noop $0.863\to0.962$, Tilt X $0.659\to0.866$, Tilt Y
$0.674\to0.873$) and for both coordinates.  The initialized network already
exposes much of the within-class belief on these histories, so the effect of
training is this increment and not the trained score itself.

\paragraph{Where control needs only the reward-state coordinate, training refines only that coordinate.}
Under \textsc{Reward-State Quotient}, training raises the within-class
accessibility of $\rho_t$ from $0.902$ to $0.968$, a threefold reduction in
residual error, in all 15 seeds and in both classes (Noop $0.920\to0.975$,
Tilt X $0.626\to0.876$).  The same training \emph{lowers} the within-class
accessibility of $\delta_t$, from $0.875$ to $0.798$, in all 15 seeds.  The
agent therefore resolves where the belief lies along the coordinate that
selects its action, well beyond the two-way distinction the action expresses,
and loses resolution along the coordinate that separates two states calling
for the same action.  The loss is partial: $\delta_t$ remains far more
accessible than under any control.  Because $\delta_t$ carries about $60\%$
of the within-class variance of $b_t$ in this condition, the two effects
nearly cancel in the full-belief score ($0.885\to0.865$), which is therefore
not an informative summary for a quotient condition.  The global probes of
Figure~\ref{fig:ladder-results}c move in the same two directions.  The
within-class scores add that both changes hold inside regions of constant
action, and against the initialized network on identical histories.

This pattern is what the conjecture of Section~\ref{sec:hypotheses}
predicts.  The action region is not closed under
updating: two histories in the same region can be sent to different regions
by the same next observation, depending on where in the region they started.
A statistic that determines the policy and can be updated recursively must
retain that position, although the current action does not depend on it.  A
representation of region identity alone predicts no within-class gain in
either condition, and a non-specific sharpening of the representation with
training predicts a gain in $\delta_t$ under \textsc{Reward-State Quotient}.
Neither is observed.

\paragraph{Trivial Quotient.}
All 15 \textsc{Trivial Quotient} policies take a single action, so there is
no between-class component and no within-class test.  We report the global
contrast against matched initialization for completeness.  No coordinate is
needed for control here, yet accessibility rises modestly for both: residual
error falls $1.4$-fold for $b_t$ ($0.807\to0.861$), against $2.4$- to
$4.3$-fold for the coordinates that select the action under the other two
conditions.  Training therefore adds some belief accessibility without a
behavioral need, and the task-dependent effects above are differences in
degree.  The comparison matters for $\delta_t$: against matched
initialization its score rises ($0.697\to0.749$, in 13 of 15 seeds),
whereas Figure~\ref{fig:ladder-results}c, which probes the initialized
network on its own rollouts, shows its error rising.  The two comparisons
differ only in the histories on which the initialized network is probed.  This row is also the least certain: re-evaluating the final
\textsc{Trivial Quotient} checkpoints gave global scores $0.02$ higher on
average than those logged during training, whereas the other two conditions
reproduced to within $10^{-4}$.

\paragraph{The within-class belief is not a by-product of the action output.}
Inside an action class the chosen action is constant, but how strongly the
policy prefers it is not.  That preference varies with the belief, so a
within-class score could in principle reflect nothing more than the action
output.  Two measurements rule this out.  The policy head is a linear map
from the 64-dimensional residual stream to three action logits.  Action
probabilities depend only on differences between logits, so
only two directions of the residual stream affect the action, and activity
in the remaining 62 dimensions cannot change the action at that step.  First, we project
those two directions out and probe the remaining 62 dimensions.  The
within-class scores are unchanged: $0.950$ against $0.951$ for $b_t$ under
\textsc{Full-State Quotient}, and $0.968$ and $0.797$ against $0.968$ and
$0.798$ for $\rho_t$ and $\delta_t$ under \textsc{Reward-State Quotient}.
Second, we probe the three logits alone.  They recover less: $0.74$ for
$b_t$ under \textsc{Full-State Quotient}, and $0.84$ for $\rho_t$ and $0.04$
for $\delta_t$ under \textsc{Reward-State Quotient}.  The action output
therefore carries part of the within-class belief along the coordinates
that select the action, and none of $\delta_t$ when states 1 and 2 are
action-equivalent.  The residual stream holds a more complete
representation, including $\delta_t$ at $0.80$, in dimensions the action
readout does not use.  This locates the decodable belief; it does not show
how the network uses it.

\paragraph{Controls and scope.}
Within-class probes refit after shuffling each episode's history, after
replacing it with random valid inputs, or after permuting labels within
class average between $-0.03$ and $0.05$ across seeds for trained and
matched-initialization networks; no seed exceeds $0.08$, and the lowest
single-seed score is $-0.11$.  As in
Appendix~\ref{app:probes}, these are descriptive out-of-distribution
controls, not calibrated permutation tests.  Continuing seed 42 to
$4\times10^{9}$ steps leaves the two multi-class contrasts nearly unchanged
(\textsc{Full-State Quotient} $b_t$: $+0.098$ against $+0.102$ at
$2\times10^{9}$; \textsc{Reward-State Quotient} $\rho_t$: $+0.059$ against
$+0.058$, $\delta_t$: $-0.141$ against $-0.124$) and shrinks the
\textsc{Trivial Quotient} contrast ($+0.013$ against $+0.048$); this is one
seed and not an additional replicate.  Finally, these scores measure
affine accessibility, not use; the steering experiments of
Section~\ref{sec:belief-steering} and Appendix~\ref{app:ladder-steering}
address whether the policy acts on the decoded coordinates.
\endgroup

\section{RockSample}
\label{app:rocksample-appendix}

\subsection{Environment}
\label{app:rocksample-environment}

We use RockSample$(5,7)$, with a $5\times5$ grid, start position $(0,2)$,
and rocks at $(1,0)$, $(2,1)$, $(1,2)$, $(2,2)$, $(4,2)$, $(0,3)$,
and $(3,4)$. Coordinates are $(x,y)$ with origin at the southwest corner.
Rock qualities are independently Good or Bad with equal probability at
reset. The twelve actions are four compass moves, Sample, and seven
rock-specific Check actions. Sampling at a rock returns $+10$ if it is Good
and $-10$ if it is Bad, then sets its current quality to Bad. Moving east
off the grid ends the episode with reward $+10$; other moves and checks
have zero reward. Boundary moves and sampling an empty cell leave the
state unchanged with zero reward. Episodes are capped at 100 actions.
The policy observes its position, the fixed rock locations, the latest
sensor symbol (Good, Bad, or None), and the preceding action.

\subsection{Marginal and joint belief targets}
\label{app:rocksample-filter}

Let $Q_{i,t}\in\{0,1\}$ be the \emph{current} quality of rock $i$, and let
\(m_{i,t}=\Pr(Q_{i,t}=1\mid h_t)\), where $h_t$ contains the observed
positions, executed actions, and sensor symbols up to the next decision.
For a Check action at Euclidean distance $d$ from the selected rock, the
probability of a correct reading is
\begin{equation}
  c(d)=\frac{1+2^{-d/d_{1/2}}}{2},\qquad d_{1/2}=20.
  \label{eq:rocksample-sensor}
\end{equation}
Each additional $d_{1/2}=20$ units of distance halves the difference
between the sensor's probability of a correct reading and $1/2$.
At distance zero the reading is exact; at large distance it approaches an
uninformative coin flip. For example, the probability of a correct reading
is $1$ at distance zero, $3/4$ at distance 20, and $5/8$ at distance 40.
There is one belief coordinate $m_{i,t}$ per rock: the probability that
the rock is currently Good. The probability that it is currently Bad is
$1-m_{i,t}$. Writing $c=c(d)$, a Check updates the selected coordinate
using one of two rules, depending on the sensor reading:
\begin{equation}
  m_{i,t+1}=
  \begin{cases}
    \displaystyle\frac{c\,m_{i,t}}{c\,m_{i,t}+(1-c)(1-m_{i,t})},
      & \text{if the reading is Good},\\[1em]
    \displaystyle\frac{(1-c)m_{i,t}}{(1-c)m_{i,t}+c(1-m_{i,t})},
      & \text{if the reading is Bad}.
  \end{cases}
  \label{eq:rocksample-update}
\end{equation}
Both rules update the probability of Good quality; they do not maintain
separate beliefs for Good and Bad readings. All other coordinates remain
unchanged by the Check.
Repeated readings accumulate evidence through these updates. Movement
preserves the rock-quality posterior, while sampling rock $i$ sets
$m_{i,t+1}=0$ regardless of its previous quality. Reset restores all
coordinates to $1/2$.

Independent priors, separate sensing likelihoods, and these sampling
transitions preserve factorization. However, we probe both the marginal vector
\(M_t=(m_{1,t},\ldots,m_{7,t})\in[0,1]^7\) and the joint posterior
\begin{equation}
  J_t(q)=\prod_{i=1}^7
  \begin{cases}
    m_{i,t}, & q_i=1,\\
    1-m_{i,t}, & q_i=0,
  \end{cases}
  \qquad q\in\{0,1\}^7.
  \label{eq:rocksample-joint}
\end{equation}
For each proposed configuration $q$, this multiplies the probability
assigned to each rock's proposed quality. The expression also applies
when a rock's quality is known with certainty ($m_{i,t}=0$ or $1$).
The joint target lies in a simplex over 128 configurations, with affine
dimension 127, although its factorized subset has only seven parameters.

\begin{figure}[!b]
  \centering
  \includegraphics[width=\columnwidth]{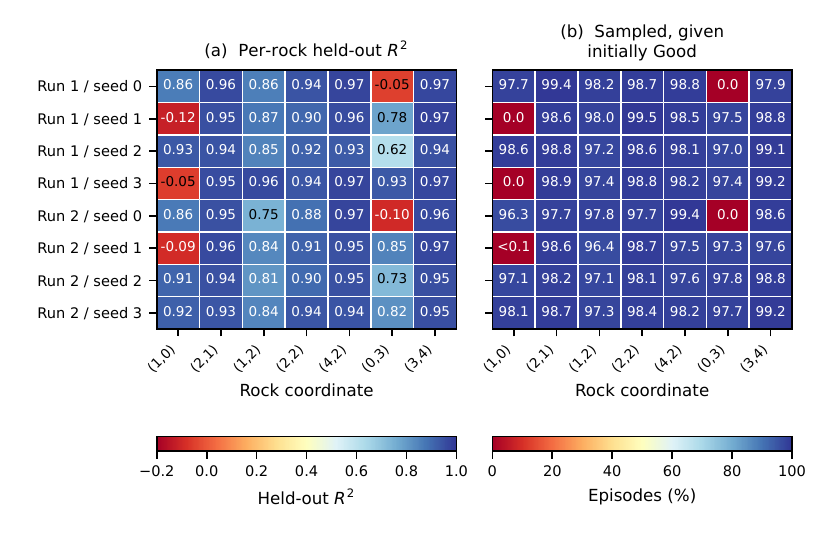}
  \caption{\textbf{Weak belief coordinates coincide with neglected rocks.}
  \textbf{(a)} Per-rock held-out $R^2$ of final affine probes on all policy
  timesteps for eight agents. \textbf{(b)} Probability of sampling each rock
  conditional on its being initially Good, from 4,096 independent
  sampled-policy episodes per agent. Matching rows and columns place
  representation accessibility beside collection behavior. The three
  higher-return agents collect all seven rocks; each of the other five
  nearly always omits its poorly decoded coordinate. Run-2 seed 1 has
  one initially-Good sample at $(1,0)$, shown as $<0.1\%$. The panels
  have separate color scales: $R^2$ and percentage of episodes.
  Hidden qualities enter only the behavioral conditioning, never the
  policy inputs or Bayesian belief targets.}
  \label{fig:rocksample-coordinates}
\end{figure}

\subsection{Training, probe protocol, and checkpoint trajectories}
\label{app:rocksample-protocol}

The policies use a transformer with three layers,
width 128, four attention heads, rotary positional embeddings, and a
32-step attention lookback per layer (96 steps across three layers).
The input has 31 coordinates. PPO uses 8,192 parallel environments and
128 rollout steps, giving batches of 1,048,576 transitions. Each update
uses 16 epochs and 64 minibatches of 16,384 transitions, learning rate
$10^{-3}$, clipping parameter $0.3$, entropy coefficient $0.05$, adaptive
KL penalty with target $0.1$ and initial coefficient $0.2$, value-loss
coefficient $0.5$, and gradient-norm cap $0.5$. Discounting is $\gamma=0.99$
with GAE parameter $\lambda=0.95$; reported returns are undiscounted sums
of environment rewards. The value-loss clipping is effectively deactivated.

\begin{figure}[!t]
  \centering
  \includegraphics[width=\columnwidth]{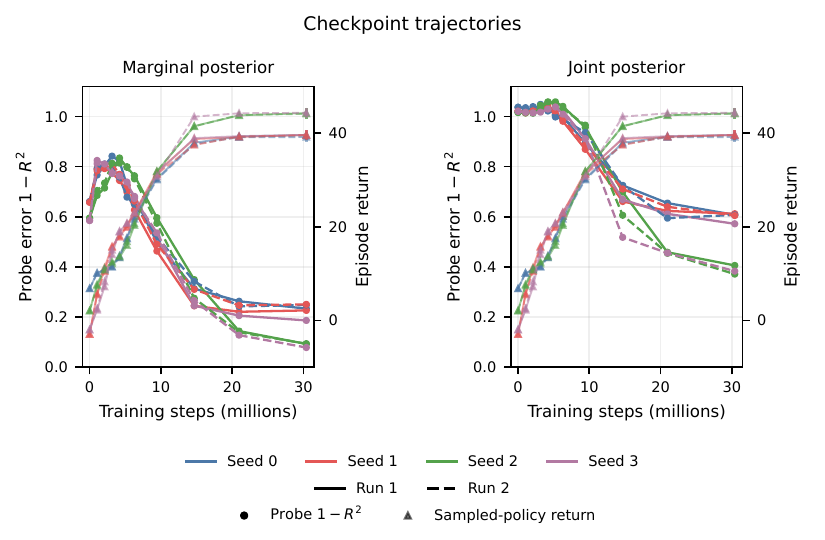}
  \caption{\textbf{Checkpoint trajectories.} Each panel contains all four
  seeds in both runs: marginal posterior at left, joint posterior at right.
  Colors identify seeds; solid and dashed lines identify runs 1 and 2.
  Circles show held-out affine-probe error $1-R^2$ (left axis; lower means
  better fit); fainter triangles show sampled-policy episode return
  (right axis). Every point is measured at
  initialization or one of ten archived checkpoints, using that
  checkpoint's own histories. Return means use all 512 probe-collection
  episodes; probe scores use the 256 test episodes. Final-return error bars
  show 1.96 times the episode SEM; probe uncertainty is not shown.
  Lines connect measurements and do not imply
  unmeasured checkpoints. Seed 3 enters different final return and belief-fit
  basins across runs: its higher-return run also has the larger final $R^2$
  for both targets. Numerical values and evaluation details are in
  Appendix~\ref{app:rocksample-protocol}.}
  \label{fig:rocksample-learning}
\end{figure}

Training ends after
29 updates, or 30,408,704 environment steps for each of the four seeds.
Checkpoints are saved at updates
1, 2, 3, 4, 5, 6, 9, 14, 20, and 29. Together and including
initialization, these yield 88 measurements across eight agents (Figure~\ref{fig:rocksample-learning}).
For each frozen checkpoint we collect 512 independently reset, complete
episodes using sampled actions. A fixed episode split assigns 256 episodes to fitting and
256 to testing and we probe the latest-position representation after the
final layer normalization.

\subsection{Localizing failures across runs and seeds}
\label{app:rocksample-diagnosis}

For every lower-return final policy, the probe predicts one rock's belief
less accurately than simply predicting that belief's mean over the
held-out data at every decision ($R^2<0$;
Figure~\ref{fig:rocksample-coordinates}). The true Bayesian belief varies
across these decisions, but the probe's squared error exceeds that of
the constant-mean prediction. The affected rock is at $(0,3)$ for both
seed-0 policies and at $(1,0)$ for both seed-1 policies and run-1 seed 3.

Table~\ref{tab:rocksample-divergence} follows seed 3, whose two runs separate
between saved updates 9 and 14.
For each of the other six rocks, the probe outperforms its constant-mean
baseline. We refer to the affected rocks as neglected rocks.
Checks of the affected rock also produce much smaller changes in the
probe's predicted belief than in the true Bayesian belief. The mean
absolute change in the prediction is only 16--21\% of the mean absolute
Bayesian change (Table~\ref{tab:rocksample-rock}). We compare beliefs and
probe predictions immediately before each Check and at the following
decision, including every held-out Check for which that decision occurs
in the same episode. Thus, probing identifies weak tracking of evidence the agent actually encounters.

We evaluate each final policy on 4,096 additional episodes, separate
from those used for probing. The lower-return agents check the affected
rock in 83--86\% of episodes but almost never collect it when it is Good:
four agents never do so, and run-2 seed 1 does so in just one of 2,059
episodes in which the rock starts Good (Table~\ref{tab:rocksample-rock}).
In contrast, each higher-return agent collects each rock in at least
97\% of episodes in which that rock starts Good. Thus, poor belief
decoding for a particular rock accompanies a failure to collect it,
despite frequent checks. Since each rock starts Good with probability
$1/2$ and collecting a Good rock earns $10$, missing one rock's Good
samples would forgo an average reward of $\frac12\times10=5$, consistent
with the observed return gap. This association does not establish that
poor belief representation causes the collection failure.

\begin{table}[!t]
  \centering
  \small
  \caption{Neglected-rock diagnoses for the five lower-return policies.
  $R^2$ uses all held-out rows of the 512-episode probe collection.
  The change column gives mean absolute Bayesian and decoded updates over
  all eligible held-out checks. Check is the percentage of the separate
  4,096 confirmation episodes containing at least one check of this rock;
  Sample / Good counts episodes that sample it among those in which it
  was initially Good. Privileged quality labels are used only for this
  behavioral conditioning, never for belief targets.}
  \label{tab:rocksample-rock}
  \begin{tabular}{ccrrcr}
    \toprule
    Run / seed & Rock & $R^2$ & Check (\%) & $|\Delta m|\to|\Delta\widehat m|$ & Sample / Good\\
    \midrule
    1 / 0 & $(0,3)$ & $-0.048$ & 86.2 & $0.187\to0.039$ & 0 / 2,003\\
    1 / 1 & $(1,0)$ & $-0.117$ & 83.3 & $0.218\to0.041$ & 0 / 2,059\\
    1 / 3 & $(1,0)$ & $-0.052$ & 82.6 & $0.216\to0.038$ & 0 / 2,059\\
    2 / 0 & $(0,3)$ & $-0.096$ & 82.9 & $0.202\to0.032$ & 0 / 2,003\\
    2 / 1 & $(1,0)$ & $-0.089$ & 85.3 & $0.208\to0.039$ & 1 / 2,059\\
    \bottomrule
  \end{tabular}
\end{table}

\begin{table}[!t]
  \centering
  \small
  \caption{Seed 3's trajectories separate between saved updates 9 and 14.
  Return and Sample use all 512 evaluation episodes at each checkpoint;
  $R^2$ uses all timesteps of the 256 probe-test episodes. Sample is the
  percentage of episodes sampling $(1,0)$ regardless of initial quality,
  unlike the conditional-Good diagnostic in Figure~\ref{fig:rocksample-coordinates}.
  Since approximately half of reset rocks are Good, 50\% overall sampling
  is consistent with collecting nearly every Good rock.}
  \label{tab:rocksample-divergence}
  \begin{tabular}{ccrrr}
    \toprule
    Run & Update & Return & $(1,0)$ $R^2$ & Sample (\%)\\
    \midrule
    1 & 9  & 31.367 & $-0.072$ & 1.17\\
    2 & 9  & 30.820 & 0.047 & 9.96\\
    1 & 14 & 38.945 & $-0.055$ & 0.39\\
    2 & 14 & 43.535 & 0.634 & 49.02\\
    1 & 29 & 39.629 & $-0.052$ & 0.00\\
    2 & 29 & 44.355 & 0.916 & 50.98\\
    \bottomrule
  \end{tabular}
\end{table}

\subsection{Belief steering}
\label{app:rocksample-steering}

We steer the three policies that reach the upper plateau (run 2 seed 3, run 1 seed 2, and run 2 seed 2) at their final 30M-step checkpoints, and again after continuing each to 330M steps with unchanged hyperparameters.
All maps are fitted separately for each policy, checkpoint, rock, and site.

\paragraph{Twins.}
For rock \(i\), the twin of a recorded history has the same positions and actions and differs only in that the Good and Bad sensor symbols are exchanged on every Check of rock \(i\).
Let \(h_t\) and \(\tilde h_t\) denote the latest-position residuals of the original and twin histories at one site.
We use every decision after rock \(i\) has first been checked and before it is sampled.

\paragraph{The twin in belief terms.}
The twin has an exact meaning as a belief.
Recall from Appendix~\ref{app:rocksample-filter} that \(m_{i,t}\) is the exact Bayesian probability that rock \(i\) is Good, given the positions, actions, and sensor readings so far, and that a Check of rock \(i\) from distance \(d\) returns the correct sensor reading with probability \(c=c(d)\) (Eq.~\eqref{eq:rocksample-sensor}).
It is easiest to follow the odds that the rock is Good, \(m_{i,t}/(1-m_{i,t})\).
Before any Check, \(m_{i,t}=1/2\) and the odds are 1:1.
By Eq.~\eqref{eq:rocksample-update}, a Good sensor reading multiplies the odds by \(c/(1-c)\), and a Bad sensor reading divides them by the same factor.
The factor is the same in both cases because the sensor is equally reliable for Good and Bad rocks.
For example, at distance 20 the factor is 3, so two Good sensor readings from that distance take the odds from 1:1 to 3:1 and then to 9:1, which is \(m_{i,t}=0.9\).
The twin has the same positions and actions, so its Checks are made from the same distances and have the same factors.
It differs only in that every Good sensor reading for rock \(i\) is replaced by Bad, and every Bad one by Good.
Wherever the original episode multiplies the odds, the twin divides them.
In the example, the twin's odds are 1:9, which is a probability of 0.1.
In general, odds of \(a{:}b\) in the original episode become \(b{:}a\) in the twin, so the twin's probability is \(1-m_{i,t}\) at every step before rock \(i\) is sampled.
The sensor readings for the other rocks are unchanged, so their probabilities are the same in both episodes.
Twin steering therefore has a target belief, just as Eq.~\eqref{eq:belief-intervention} does: \(1-m_{i,t}\) for rock \(i\) and the current value for every other rock.
This is the counterpart of replacing \(\rho_t\) by \(1-\rho_t\) in Section~\ref{sec:belief-steering}.
The twin's activations show what the residual stream looks like when the network has received the evidence for that belief.

\paragraph{Steering map.}
A single affine map \(g_i:\mathbb{R}^{128}\to\mathbb{R}^{128}\) is fitted by least squares to predict the displacement to the other member of each pair, using originals and twins together: \(g_i(h_t)\approx\tilde h_t-h_t\) and \(g_i(\tilde h_t)\approx h_t-\tilde h_t\).
The steered activation is
\begin{equation}
  h_t' = h_t+\lambda\,g_i(h_t) .
\end{equation}
During steering the map sees only the live activation, never a twin, so it must work out the current state of rock \(i\) from that activation before it can write the opposite state.
This is the structure of Eq.~\eqref{eq:belief-intervention}, with the written change fitted on twins instead of by regression.
It is applied at every decision until rock \(i\) is sampled, and actions are sampled from the steered policy.
Because \(g_i\) is fitted on both members of each pair, the same map steers a Good rock towards Bad and a Bad rock towards Good.
To test how much of the activation the edit needs to change, Table~\ref{tab:rocksample-steering-variations} also reports steering in which the predicted change is restricted to \(r\) directions.
These are the \(r\) directions along which twins differ most from their originals (the leading \(r\) right singular vectors \(U_{i,r}\in\mathbb{R}^{r\times128}\) of \(\tilde h_t-h_t\)), and the restricted rule is \(h_t' = h_t + \lambda\,g_i(h_t)\,U_{i,r}^\top U_{i,r}\).
With four or eight directions the result matches the unrestricted map.
The edit therefore changes only a small part of the 128-dimensional activation, and the restriction is not needed in the steering rule.
With \(r=4\) the rule is exactly Eq.~\eqref{eq:belief-intervention} with \(D(h)=hU_{i,4}^\top\), \(E=U_{i,4}\), and target \(y_t^*=(h_t+g_i(h_t))U_{i,4}^\top\): four numbers are decoded, replaced by the values predicted for the twin, and written back.
With a single direction the edit is weaker at 30M, where a Good rock is still sampled in 11.6\% of episodes and a Bad rock in only 43.6\%.
At 330M a single direction is close to the unrestricted map (1.1\% and 84.6\%): with further training, one direction comes to carry most of the effect.

\begin{table}[!t]
  \centering
  \small
  \setlength{\tabcolsep}{4pt}
  \caption{\textbf{RockSample steering across checkpoints, sites, ranks, and
  strengths.} Fraction of held-out episodes in which the steered rock is
  sampled when it is Good (steered towards Bad) or Bad (steered towards
  Good), and in which the other Good rocks are sampled. Entries pool seven
  rocks and three agents (21,504 episodes per steered-rock entry); Wilson
  95\% half-widths are at most 0.007. Uniform random actions reuse the
  same environment seeds at both checkpoints. Unless stated, steering acts
  after block 1 at full rank with \(\lambda=1.25\); forward-model steering uses \(\lambda=1.5\).}
  \label{tab:rocksample-steering-variations}
  \begin{tabular}{@{}lcccccc@{}}
    \toprule
    & \multicolumn{3}{c}{30M steps} & \multicolumn{3}{c}{330M steps} \\
    \cmidrule(lr){2-4}\cmidrule(l){5-7}
    Variation & Good & Bad & Other Good & Good & Bad & Other Good \\
    \midrule
    Intact policy & 0.980 & 0.013 & 0.978 & 0.985 & 0.010 & 0.986 \\
    Uniform random actions & 0.187 & 0.187 & 0.191 & 0.187 & 0.187 & 0.191 \\
    Twin steering & 0.016 & 0.925 & 0.973 & 0.011 & 0.954 & 0.976 \\
    Matched random direction & 0.823 & 0.009 & 0.968 & 0.809 & 0.011 & 0.957 \\
    Forward-model (Haufe) steering & 0.041 & 0.673 & 0.899 & 0.079 & 0.852 & 0.964 \\
    \midrule
    After block 2 & 0.022 & 0.886 & 0.964 & 0.012 & 0.970 & 0.975 \\
    After block 3 & 0.057 & 0.685 & 0.842 & 0.073 & 0.841 & 0.877 \\
    After final norm & 0.043 & 0.634 & 0.917 & 0.050 & 0.736 & 0.942 \\
    \midrule
    Rank 1 & 0.116 & 0.436 & 0.957 & 0.011 & 0.846 & 0.980 \\
    Rank 2 & 0.017 & 0.858 & 0.973 & 0.010 & 0.876 & 0.979 \\
    Rank 4 & 0.014 & 0.918 & 0.976 & 0.011 & 0.954 & 0.978 \\
    Rank 8 & 0.016 & 0.924 & 0.975 & 0.011 & 0.955 & 0.977 \\
    \midrule
    \(\lambda=0.5\) & 0.503 & 0.046 & 0.983 & 0.322 & 0.080 & 0.984 \\
    \(\lambda=0.75\) & 0.062 & 0.500 & 0.979 & 0.023 & 0.635 & 0.984 \\
    \(\lambda=1\) & 0.020 & 0.835 & 0.978 & 0.009 & 0.891 & 0.981 \\
    \(\lambda=1.5\) & 0.015 & 0.950 & 0.968 & 0.013 & 0.970 & 0.968 \\
    \bottomrule
  \end{tabular}
\end{table}

\paragraph{Selection and confirmation.}
The site (after block 1) and strength (\(\lambda=1.25\)) were selected using 512 fitting episodes and 512 evaluation episodes per condition from one pair of seeds.
We then refitted every map on 512 new episodes and evaluated 1,024 new episodes per condition, with new seeds for both; all reported numbers are from this confirmation (Table~\ref{tab:rocksample-steering-variations}).
In each evaluation episode the steered rock's quality is fixed and the other rocks are drawn at random.
The matched random direction replaces each steering displacement by one of equal norm along a fixed random direction orthogonal to the affine belief probe.
Forward-model (Haufe) steering is Eq.~\eqref{eq:belief-intervention} with \(D\) the affine probe of the seven rock beliefs, \(E\) a regression of activations on those beliefs that also includes position, time, previous action, sensor symbol, and sampled-rock indicators as regressors, rescaled so that a unit step changes one decoded belief by one.
Its target is the same as that of twin steering: \(1-m_{i,t}\) for the steered rock, where \(m_{i,t}\) is computed by the exact filter from the sensor readings that the steered rover actually receives.
Its site (after block 1) and strength (\(\lambda=1.5\)) were selected on the same selection seeds, among the four sites and seven strengths between 0.5 and 3, by the difference between the two sampling rates less any loss in collection of the other Good rocks; the reported numbers are from the confirmation episodes.
Decoded beliefs are read by an affine probe after the final layer normalization, fitted on unsteered episodes.
Table~\ref{tab:rocksample-steering-readout} reports them, averaged over all decisions before the steered rock is sampled.

\begin{table}[!t]
  \centering
  \small
  \setlength{\tabcolsep}{4pt}
  \caption{\textbf{Decoded belief and rover behavior under steering.}
  ``Decoded'' is the probability that the steered rock is Good according to
  the affine probe after the final layer normalization, averaged over all
  decisions before that rock is sampled. It is given for rocks that are Good
  (steered towards Bad) and for rocks that are Bad (steered towards Good). For
  the intact policy the same columns give rocks that are Good and Bad without
  steering, and so show the decoded probability for a rock of each quality.
  ``Exits'' is the fraction of episodes in which the rover leaves the grid, and
  ``Checks'' is the mean number of Checks of the steered rock per episode.
  The matched random direction has the same size as the twin edit.
  Episodes, agents, and pooling are those of
  Table~\ref{tab:rocksample-steering-variations}; steering acts after block 1.}
  \label{tab:rocksample-steering-readout}
  \begin{tabular}{@{}lcccccccc@{}}
    \toprule
    & \multicolumn{4}{c}{30M steps} & \multicolumn{4}{c}{330M steps} \\
    \cmidrule(lr){2-5}\cmidrule(l){6-9}
    & \multicolumn{2}{c}{Decoded} & & & \multicolumn{2}{c}{Decoded} & & \\
    \cmidrule(lr){2-3}\cmidrule(lr){6-7}
    Condition & Good & Bad & Exits & Checks & Good & Bad & Exits & Checks \\
    \midrule
    Intact policy & 0.71 & 0.14 & 0.999 & 2.78 & 0.69 & 0.14 & 1.000 & 2.38 \\
    Twin steering & 0.12 & 0.69 & 0.993 & 3.16 & 0.13 & 0.68 & 0.999 & 2.49 \\
    Matched random direction & 0.68 & 0.14 & 0.884 & 4.90 & 0.62 & 0.14 & 0.919 & 4.23 \\
    Forward-model (Haufe) steering & 0.05 & 1.09 & 0.814 & 5.03 & 0.15 & 0.74 & 0.943 & 3.66 \\
    \bottomrule
  \end{tabular}
\end{table}

\paragraph{Testing persistence of sampling intentions after belief edits.}
\citet{bush2025planning} decode and steer an agent's future moves. We ask whether these policies hold a commitment to sample a particular rock that would outlast a change of belief.
A linear readout of which rock will be sampled next, evaluated on held-out episodes at least two steps before the Sample, reaches accuracy 0.816 from activations after block 3 at 30M (0.801 at 330M). The same readout from the exact belief, the observation, and the sampled-rock indicators reaches 0.813 (0.796), and 0.450 (0.489) without the belief.
Under steering at 30M, the readout after the final layer normalization names the steered rock on 3\% of decisions instead of 40\% when a Good rock is steered towards Bad, and on 41\% instead of 3\% in the opposite direction.
To test commitment directly, we rerun episodes with identical random draws and intervene only from the decision at which the intact policy samples a Good rock.
Replacing the final activation from that decision onward with that of the twin leaves the rock sampled in 0.7\% of episodes at 30M and 0.3\% at 330M, no more than the rate for rocks that are Bad, and the action differs on that same decision in over 99\% of episodes.
The policy therefore acts on its current belief.
Steering after block 1 is slower when switched on late, because positions already cached retain the original evidence: started at that same decision, it leaves the rock sampled in 14\% of episodes at 30M and 44\% at 330M, falling to 1.4\% and 10\% when started eight decisions earlier.

\subsection{Why forward-model (Haufe) steering is insufficient in RockSample: PC and twin-difference diagnostics}
\label{app:rocksample-pc-diag}

In the smaller environments of Sections~\ref{sec:belief-steering} and~\ref{sec:moving-reward-steering}, steering follows \citet{balcells2026large} by fitting an affine belief-to-activation map \(E\) via least-squares regression of activations \(x_t\) on beliefs \(b_t\).
When activations and beliefs are centered (written here in column-vector form, transposing the row-vector convention of Eq.~\eqref{eq:belief-intervention}), this forward-model map is the Haufe transform \(E = \operatorname{Cov}(x_t, b_t)\operatorname{Cov}(b_t)^{-1}\) \citep{haufe2014interpretation}: each column \(e_i\) gives the average activation pattern that co-varies with belief coordinate \(i\).
Those tasks are much simpler than \textsc{RockSample}: each factor has three hidden states, so its belief has two free coordinates and one map \(E\) covers every target belief; there is no rover position and no record of which rocks have been sampled; and the agents are trained without a critic.
In them, steering with \(E\) was effective.
Steering with \(E\) can also write any target belief, such as the separate \(\rho_t\) and \(\delta_t\) edits or the targets of the moving-reward transfer, whereas a twin supplies only the flipped belief.
In \textsc{RockSample}, steering with \(E\) at the same site (\texttt{block1}), fitted with the additional regressors and given the same target as twin steering (Appendix~\ref{app:rocksample-steering}), also changes sampling in the intended direction, far more than a random direction does, so the direction found by regression matters to the policy (Table~\ref{tab:rocksample-steering-variations}).
But it is weaker than twin steering: at 30M steps it leaves steered \textsc{Good} rocks sampled in 4.1\% of episodes (vs.\ 1.6\% for twin steering), raises steered \textsc{Bad} rocks only to 67.3\% (vs.\ 92.5\%), and lowers collection of the other six \textsc{Good} rocks from 97.8\% to 89.9\%.
At 330M the gap is narrower: 7.9\%, 85.2\%, and 96.4\%, against 1.1\%, 95.4\%, and 97.6\% for twin steering.
When a regression-fitted map falls short in this way and a twin episode can be constructed, we find the map fitted on twins preferable; in this paper that is the case in \textsc{RockSample}, the most complex environment we study.

To understand why steering with \(E\) is weaker here---and what structure the twin differences \(\tilde h_t - h_t\) capture---we ran a principal-component (global PCA of raw activations \(h_t\)) and twin-difference SVD diagnostic (writing \(U_i \in \mathbb{R}^{4\times 128}\) for the leading four right singular vectors of \(\tilde h_t - h_t\)) across all six exact upper-plateau checkpoints (agents~0--2 at 30M / update~29 and 330M / update~316; fit seed~77003, held-out evaluation seed~79031, 512 episodes per split).
The four paragraphs below describe what we found and how it relates to the earlier sections.
The measurements are descriptive: they suggest reasons for the gap but do not establish them.

\paragraph{1. Correlational confounding with belief-invariant state.}
Because an RL policy chooses actions based on beliefs, on-policy rollouts exhibit selection bias: the rover drives toward rocks it believes are \textsc{Good} and skips rocks it believes are \textsc{Bad}.
Writing activations schematically as \(h_t = A b_t + B z_t\), where \(z_t\) collects belief-invariant trajectory state (rover position \((x,y)\), elapsed time \(t\), sampled-rock history, and other rocks), a regression of activations on beliefs alone recovers \(E = \operatorname{Cov}(h_t, b_t)\operatorname{Cov}(b_t)^{-1} = A + B\operatorname{Cov}(z_t, b_t)\operatorname{Cov}(b_t)^{-1}\); even with infinite rollout data, the second term persists whenever the policy correlates \(z_t\) with \(b_t\).
The map \(E\) that we use adds position, time, previous action, sensor symbol, and sampled-rock indicators as regressors (Appendix~\ref{app:rocksample-steering}).
This removes the second term for those variables, but only for the variables we listed and only for their linear effect.
Anything else that accompanies a belief in recorded episodes can still be absorbed into \(E\): for example, the route the rover is following, which rock it will visit next, or combinations of position and time.
We do not claim to know which of these is responsible.
What we observe is that, at 30M, behavior that has nothing to do with the steered rock suffers under steering with \(E\) (Tables~\ref{tab:rocksample-steering-variations} and~\ref{tab:rocksample-steering-readout}): collection of the other \textsc{Good} rocks falls from 97.8\% to 89.9\%, the rover leaves the grid in 81.4\% of episodes instead of 99.9\%, and it Checks the steered rock 5.0 times per episode instead of 2.8.
The edit made with \(E\) is also larger than the twin edit, about twice as large when a \textsc{Bad} rock is steered towards \textsc{Good} (a mean displacement norm of 41.2 against 20.8), so part of this may come from its size alone.
At 330M the disturbance is small: 96.4\%, 94.3\%, and 3.7, against 98.6\%, 100.0\%, and 2.4 without steering.
Twin steering leaves these nearly unchanged at both checkpoints (97.3\%, 99.3\%, and 3.2 at 30M), although a random direction of the size of the twin edit does not (96.8\%, 88.4\%, and 4.9).
By contrast, counterfactual twins hold \(z_t\) strictly identical (\(\Delta z_t = 0\)) while flipping only rock \(i\)'s sensor symbols, so subtracting cancels \(B z_t\) before any regression occurs (\(\tilde h_t - h_t = A(\tilde b_t - b_t)\)).
For reference, we measured how much of each direction at \texttt{block1} lies within the four directions along which the activations vary most (the top four global principal components).
A regression of activations on beliefs alone, without the additional regressors, has 70.3\% (30M) and 71.0\% (330M) of its squared length there, and overlaps the 2D position probe subspace by 5.3\% and 4.7\%.
With the additional regressors (measured before the final rescaling step of Appendix~\ref{app:rocksample-steering}), these fall to 29.3\% and 38.4\%, and the overlap with the position subspace falls below 0.1\%.
The regressors therefore remove what they were meant to remove.
After them, the regression direction is no more concentrated in those four components than the single direction along which twins differ most (36.8\% and 44.8\%); the four twin directions \(U_i\) together have 18.5\% and 22.6\%.
Those principal components also carry beliefs and value (Table~\ref{tab:rocksample-global-pca}), so these figures describe the directions; they do not by themselves show that any of them is contaminated.
The twin directions \(U_i\) at \texttt{block1} have \(\le 0.006\) subspace overlap with position, time, and sampled-rock probe subspaces, and overlap the value-probe direction by 0.007 (30M) and 0.004 (330M)---below the \(4/128 = 3.1\%\) random-subspace baseline.

\begin{table}[!t]
  \centering
  \footnotesize
  \setlength{\tabcolsep}{3pt}
  \caption{\textbf{Global activation PCA across depth in \textsc{RockSample}.}
  Held-out linear \(R^2\) (and classification accuracy for next sampled rock
  \(\ge 2\) steps ahead) decoded from the top-\(k\) global principal components
  of raw activations \(h_t\), reported as 30M / 330M averages over the three
  upper-plateau agents. At \texttt{block1}, leading PCs are dominated by rover
  position and elapsed time; at \texttt{final\_norm}, PC1 alone accounts for
  91--97\% of critic value \(V\).}
  \label{tab:rocksample-global-pca}
  \begin{tabular}{@{}lrccccccc@{}}
    \toprule
    Site & Top-\(k\) & Var (\%) & Value \(V\) & Beliefs & Pos \((x,y)\) & Time \(t\) & Logits & Next rock \\
    \midrule
    \texttt{block1} & 1 & 23 / 26 & 0.46 / 0.54 & 0.16 / 0.20 & 0.52 / 0.50 & 0.55 / 0.65 & 0.04 / 0.10 & 34\% / 35\% \\
    \texttt{block1} & 4 & 47 / 57 & 0.63 / 0.67 & 0.30 / 0.34 & 0.78 / 0.72 & 0.59 / 0.70 & 0.12 / 0.18 & 43\% / 43\% \\
    \texttt{block1} & 32 & 91 / 95 & 0.75 / 0.79 & 0.53 / 0.56 & 0.94 / 0.97 & 0.70 / 0.79 & 0.53 / 0.58 & 59\% / 59\% \\
    \midrule
    \texttt{final\_norm} & 1 & 23 / 38 & 0.91 / 0.97 & 0.26 / 0.31 & 0.27 / 0.30 & 0.47 / 0.57 & 0.21 / 0.21 & 34\% / 40\% \\
    \texttt{final\_norm} & 8 & 75 / 86 & 0.98 / 0.99 & 0.83 / 0.90 & 0.49 / 0.49 & 0.69 / 0.73 & 0.69 / 0.60 & 75\% / 78\% \\
    \texttt{final\_norm} & 32 & 93 / 98 & 1.00 / 1.00 & 0.90 / 0.96 & 0.79 / 0.75 & 0.76 / 0.81 & 0.94 / 0.97 & 81\% / 80\% \\
    \bottomrule
  \end{tabular}
\end{table}

\paragraph{2. One fixed direction per rock, or several.}
Even if all confounders were removed, a linear forward model \(E \Delta b_t\) is mathematically restricted to a single fixed direction per rock: changing only rock \(i\)'s scalar belief (\(\Delta b_{t,j} = 0\) for \(j \neq i\)) yields \(E\Delta b_t = \Delta b_{t,i}\,e_i\), a scalar multiple of one vector regardless of context.
By contrast, the twin map \(g_i(h_t) = W_i h_t + c_i\) takes the full 128-D live activation \(h_t\) as input, so its output direction can vary with episode context.
The twin-difference SVD at \texttt{block1} shows that rock \(i\)'s counterfactual displacement is genuinely multi-dimensional: \(\tilde h_t - h_t\) has effective rank 3.60 at 30M (2.39 at 330M), with the top four right singular vectors capturing 73.8\% (30M) and 83.3\% (330M) of total displacement energy, and the top eight 81.3\% and 89.5\% (Table~\ref{tab:rocksample-twin-svd}).
Correlating held-out singular-vector projections \(z_{t,k} = (\tilde h_t - h_t)\cdot v_{i,k}\) with environment, belief, value, and policy quantities reveals three distinct components inside \(U_i\) at \texttt{block1}:
(i)~the large immediate input-symbol flip on Check tokens, which constitute only 8.9\% (30M) and 8.5\% (330M) of relevant rows yet carry 49.0\% and 68.0\% of SV1's squared energy;
(ii)~the smaller persistent belief carried on non-check steps, whose mean twin direction has cosine similarity only 0.81 (30M) and 0.76 (330M) with the check-token twin direction; and
(iii)~an action-gating modulation when standing on rock \(i\) (\(\mathbb{I}_{\text{at\_rock}}\), where Sample is immediately available), which dominates SV2 at 30M (\(|r| = 0.55\)) and contributes across SV2--SV3 at 330M.
Consequently, held-out linear prediction of the twin's policy-logit shift \(\Delta\text{logits}\) from \texttt{block1} twin singular coordinates jumps from \(R^2 = 0.375\) at rank~1 to \(0.628\) at rank~2 and \(0.686\) at rank~4 at 30M (\(0.370 \to 0.511 \to 0.610\) at 330M; from rank~1 to rank~4, value-change \(R^2\) rises from \(0.582 \to 0.629\) at 30M and \(0.569 \to 0.720\) at 330M).
The steering results agree with this (Table~\ref{tab:rocksample-steering-variations}).
Steering with \(E\), which is limited to one direction per rock, performs about like twin steering restricted to one direction.
At 30M the restricted twin edit leaves a \textsc{Good} rock sampled in 11.6\% of episodes and raises a \textsc{Bad} rock only to 43.6\%, and steering with \(E\) does better than that, at 4.1\% and 67.3\%.
At 330M the restricted twin edit gives 1.1\% and 84.6\%, and steering with \(E\) gives 7.9\% and 85.2\%: the same for \textsc{Bad} rocks and worse for \textsc{Good} rocks.
Twin steering gains from the further directions: with four it reaches 1.4\% and 91.8\% at 30M, and 1.1\% and 95.4\% at 330M.
This fits a picture in which the policy holds its belief about a rock in the form it needs for acting---together with what follows from that belief, such as whether to Sample when standing on the rock---and not as the single probability that the probe reports.

\begin{table}[!t]
  \centering
  \scriptsize
  \setlength{\tabcolsep}{3pt}
  \caption{\textbf{Twin-difference SVD diagnostic across checkpoints and sites.}
  Variance fraction (Var), share of each singular vector's squared energy carried by
  Check tokens (chkE; Check rows are only 8.9\% / 8.5\% of relevant rows), and the three largest
  held-out absolute Pearson correlates (\(|r|\)) for the leading four right singular
  vectors of \(\tilde h_t - h_t\), averaged across all three upper-plateau agents
  and seven rocks. \(\text{sgn}=\operatorname{sgn}(\Delta m_i)\) aligns unsigned
  indicators with the twin flip direction; \(\Delta m_i\) and \(\Delta \ell_i\)
  denote rock-\(i\) belief probability and log-odds changes, \(\Delta V\) critic
  value change, \(\Delta\text{TV}\) the total-variation distance between the action
  distributions of the twin and the original, and \(\Delta\text{log}\) the size of the
  change in policy logits. \(\mathbb{I}_{\text{chk}}\), \(\mathbb{I}_{\text{non}}\), and
  \(\mathbb{I}_{\text{at}}\) indicate a Check step, any other step, and the rover standing on rock \(i\).}
  \label{tab:rocksample-twin-svd}
  \begin{tabular}{@{}lcccc@{}}
    \toprule
    & \multicolumn{2}{c}{30M steps (update 29)} & \multicolumn{2}{c}{330M steps (update 316)} \\
    \cmidrule(lr){2-3}\cmidrule(l){4-5}
    Site / SV & Var (chkE) & Top correlates (\(|r|\)) & Var (chkE) & Top correlates (\(|r|\)) \\
    \midrule
    \texttt{block1} SV1 & 51.3\% (49.0\%) & \(\text{sgn}\!\cdot\!\Delta\text{TV}\) .78, \(\text{sgn}\!\cdot\!\Delta\text{log}\) .76, \(\Delta V\) .76 & 65.9\% (68.0\%) & \(\text{sgn}\!\cdot\!\mathbb{I}_{\text{chk}}\) .75, \(\Delta V\) .74, \(\text{sgn}\!\cdot\!\Delta\text{log}\) .68 \\
    \texttt{block1} SV2 & 13.3\% (30.0\%) & \(\text{sgn}\!\cdot\!\mathbb{I}_{\text{at}}\) .55, \(\text{sgn}\!\cdot\!\Delta\text{log}\) .38, \(\mathbb{I}_{\text{at}}\) .31 & 9.5\% (38.0\%) & \(\text{sgn}\!\cdot\!\Delta\text{log}\) .34, \(\text{sgn}\!\cdot\!\mathbb{I}_{\text{non}}\) .34, \(\text{sgn}\!\cdot\!\mathbb{I}_{\text{at}}\) .32 \\
    \texttt{block1} SV3 & 5.7\% (44.0\%) & \(\text{sgn}\!\cdot\!\mathbb{I}_{\text{chk}}\) .21, \(\text{sgn}\!\cdot\!\mathbb{I}_{\text{at}}\) .19, \(\mathbb{I}_{\text{at}}\) .15 & 4.9\% (39.2\%) & \(\text{sgn}\!\cdot\!\mathbb{I}_{\text{at}}\) .31, \(\mathbb{I}_{\text{at}}\) .26, \(\text{sgn}\!\cdot\!\Delta\text{log}\) .21 \\
    \texttt{block1} SV4 & 3.4\% (39.3\%) & \(\text{sgn}\!\cdot\!\mathbb{I}_{\text{at}}\) .12, \(\text{sgn}\!\cdot\!\mathbb{I}_{\text{chk}}\) .12, \(\mathbb{I}_{\text{at}}\) .10 & 3.0\% (47.6\%) & \(\text{sgn}\!\cdot\!\mathbb{I}_{\text{chk}}\) .12, \(\text{sgn}\!\cdot\!\mathbb{I}_{\text{at}}\) .11, \(\Delta m_i\) .11 \\
    \midrule
    \texttt{final\_norm} SV1 & 62.9\% (19.5\%) & \(\Delta V\) .95, \(\text{sgn}\!\cdot\!\Delta\text{TV}\) .90, \(\text{sgn}\!\cdot\!\Delta\text{log}\) .88 & 76.6\% (29.3\%) & \(\Delta V\) .98, \(\text{sgn}\!\cdot\!\Delta\text{log}\) .92, \(\text{sgn}\!\cdot\!\Delta\text{TV}\) .91 \\
    \texttt{final\_norm} SV2 & 9.8\% (15.7\%) & \(\text{sgn}\!\cdot\!\mathbb{I}_{\text{at}}\) .28, \(\text{sgn}\!\cdot\!\Delta\text{log}\) .28, \(\text{sgn}\!\cdot\!V\) .17 & 9.8\% (14.7\%) & \(\text{sgn}\!\cdot\!V\) .18, \(\text{sgn}\!\cdot\!\mathbb{I}_{\text{at}}\) .14, \(\Delta m_i\) .13 \\
    \bottomrule
  \end{tabular}
\end{table}

\paragraph{3. Why an early edit works best in \textsc{RockSample}.}
Global PCA of \(h_t\) across depth (Table~\ref{tab:rocksample-global-pca}) suggests why twin steering after block~1 outperforms twin steering after the final layer normalization in \textsc{RockSample} (Table~\ref{tab:rocksample-steering-variations}), and why the best site to \emph{decode} a belief differs from the best site to \emph{write} it.
Each transformer layer has a 32-step attention window (96 steps across three layers).
At \texttt{block1}, the network has performed only one round of attention, so the integrated rock beliefs are still incomplete (top-32 PC belief \(R^2 = 0.53\) at 30M and \(0.56\) at 330M, vs.\ \(0.90\) and \(0.96\) at \texttt{final\_norm}), making \texttt{final\_norm} the right site for diagnosing neglected rocks.
At the same time, \texttt{block1} keeps different rocks in nearly separate counterfactual subspaces (mean cross-rock overlap between \(U_i\) and \(U_j\) is 0.21 at 30M and 0.30 at 330M at \texttt{block1}, and 0.15 / 0.20 at \texttt{block2}), while global PC1 tracks eastward episode progress (\(|r(x)| = 0.92/0.89\), \(|r(t)| = 0.74/0.81\), \(|r(V)| = 0.67/0.74\)).
An edit after block~1, applied at every step, changes the record of past evidence about the rock that the later blocks consult.
Blocks~2 and~3 then recompute the belief, the value estimate, and the choice of the next rock from that edited record, so these remain consistent with one another.
By \texttt{block3}, cross-rock overlap rises to 0.54 (30M) and 0.53 (330M), and at \texttt{final\_norm} global PC1 alone accounts for 91.4\% (30M) and 97.5\% (330M) of critic value \(V(h_t)\) while twin SV1 correlates with \(\Delta V\) at \(|r| = 0.95\) (30M) and \(0.98\) (330M).
Moreover, each individual rock's 4D \texttt{final\_norm} twin subspace \(U_i\) already contains 18.5\% (30M) and 24.5\% (330M) of the exact critic weight-vector norm \(\|w_V\|^2\) (6--8\(\times\) the 3.1\% random baseline), and the union of all seven rock subspaces contains 82.4\% (30M) and 91.3\% (330M) of \(\|w_V\|^2\), whereas overlap with the 11D policy-head subspace stays near chance (0.097 / 0.067 vs.\ \(11/128 = 0.086\)).
An edit after the final layer normalization must instead reproduce the finished result of that computation directly, including its ties to the value estimate.
We offer this as a likely reason for the pattern in \textsc{RockSample}, not as a general rule.
In the Belief-Quotient Ladder, steering with \(E\) is stronger at later sites (Table~\ref{tab:ladder-steering-sites}), and we have not tested why the two environments differ.

\paragraph{4. Decoding a belief and writing a belief are different problems.}
Table~\ref{tab:rocksample-steering-readout} compares the two ways of steering through the belief decoded after the final layer normalization.
Without steering, the decoded probability that a rock is \textsc{Good} averages 0.71 for rocks that are \textsc{Good} and 0.14 for rocks that are \textsc{Bad} (30M).
Twin steering reproduces these values for the opposite quality: 0.12 for a \textsc{Good} rock steered towards \textsc{Bad}, and 0.69 for a \textsc{Bad} rock steered towards \textsc{Good}.
Decoded probabilities for the other rocks stay within 0.02 of their values without steering.
Twin steering thus moves the decoded belief about one rock to the value that the probe reports for a rock of the other quality, and the rover then treats the rock accordingly.

Steering with \(E\) moves the decoded probability further, to 0.05 and 1.09, which is beyond the range seen without steering.
Yet a \textsc{Good} rock steered in this way is still sampled in 4.1\% of episodes, about three times as often as a rock that is actually \textsc{Bad} (1.3\%), and a \textsc{Bad} rock is sampled in only 67.3\%.
At 330M, steering with \(E\) again moves the decoded probability of a \textsc{Bad} rock further than twin steering does (0.74 against 0.68), but the rock is sampled less often (85.2\% against 95.4\%); for a \textsc{Good} rock the decoded probabilities are similar (0.15 against 0.13) and the sampling rates are 7.9\% and 1.1\%.
At both checkpoints, then, the decoded belief moves about as far or further under steering with \(E\) than under twin steering, while the behavior moves less.

This does not make the probe unreliable.
The probe is a measuring instrument that we attach to the network; it is not part of the policy.
On unsteered episodes it tracks the exact belief, and when the activation is changed in the way a twin changes it, the decoded belief and the behavior change together.
But an edit can also move the activation along the direction to which the probe is sensitive without making the other changes that come with a real change of belief.
The probe then reports a new belief on which the policy acts only in part.
In terms of the formulas, the probe \(D = \operatorname{Cov}(b_t, h_t)\operatorname{Cov}(h_t)^{-1}\) contains the factor \(\operatorname{Cov}(h_t)^{-1}\), which discounts directions of the activation that vary for reasons unrelated to the belief~\citep{haufe2014interpretation}; the map \(E = \operatorname{Cov}(h_t, b_t)\operatorname{Cov}(b_t)^{-1}\) contains no such factor.
Decoding needs only one direction along which the belief is visible, whereas writing must reproduce every change that comes with the belief.

The statement our results support is therefore that the policy acts on the state from which the probe decodes the belief, not that it acts on the decoded number itself.
That steering with \(E\) is weaker in \textsc{RockSample} does not weaken the null result for \(\delta_t\) in the \textsc{Reward-State Quotient} agents (Appendix~\ref{app:ladder-steering-results}): the same procedure produces a strong \(\delta_t\) effect in the \textsc{Full-State Quotient} agents, so it can write \(\delta_t\) where the policy uses it, and in the \textsc{Reward-State Quotient} agents training does not refine the \(\delta_t\) probes.

\paragraph{Implications for auditing and safe steering.}
These diagnostics clarify both the value and the limits of unsupervised PC analysis as a steering audit.
Global PCA combined with twin-difference SVD identifies where high-variance non-belief state resides and describes how a candidate steering direction compares with the twin directions (at \texttt{block1}, 70\% of a regression without the additional regressors lies in the top-4 global PCs, against 29--38\% with them and 19--23\% for the four twin directions).
At the same time, it shows why one must not blindly orthogonalize steering directions against high-variance PCs at late layers: critic value \(V\) and next-rock planning legitimately \emph{depend} on rock beliefs, so protecting \texttt{final\_norm} PC1 or \(w_V\) would oppose the intended belief edit.
Protection applies only to belief-invariant state (position, time, sampled-rock memory, other rocks' beliefs), which is naturally separated from rock-specific evidence at \texttt{block1}, allowing blocks~2--3 to recompute value and planning downstream.
Finally, PCA/SVD is a descriptive audit rather than a causal guarantee: low-variance directions still carry task-critical information (at \texttt{block1}, policy logits reach \(R^2 = 0.12\text{--}0.18\) in top-4 PCs and require PCs~5--32 to reach \(0.53\text{--}0.58\)).

\begin{figure}[p]
  \centering
  \includegraphics[width=\columnwidth]{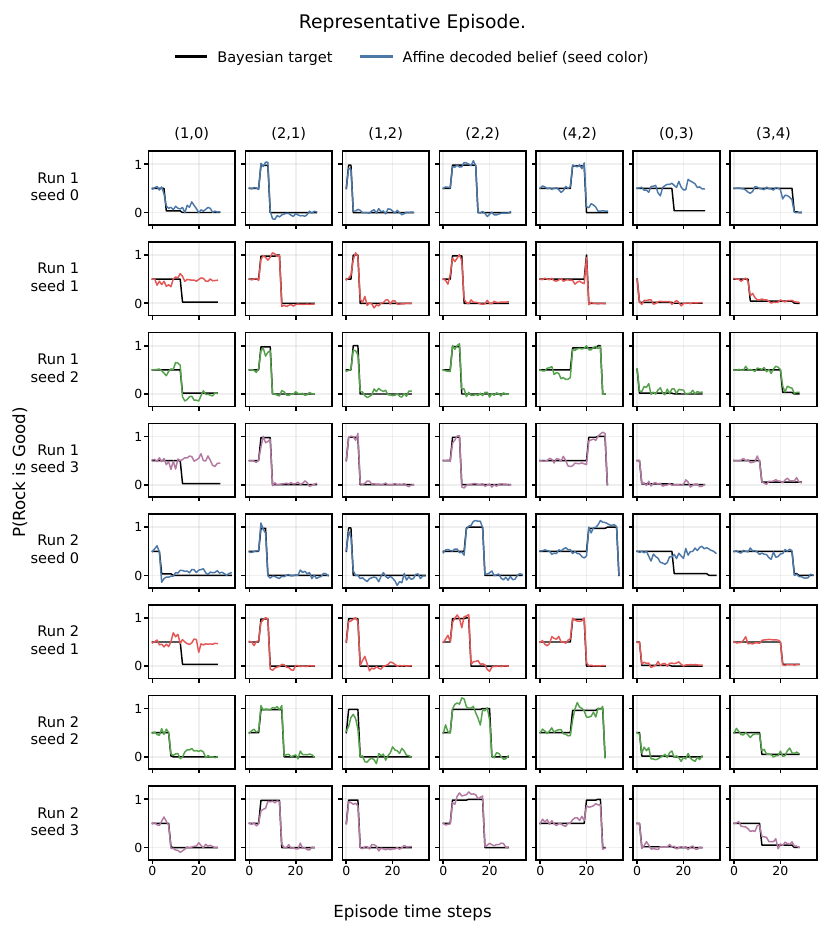}
  \caption{\textbf{Representative Episode.} Rock-by-rock Bayesian targets
  (black) and beliefs affinely decoded from final policy activations
  (seed colors), for all four seeds in both runs. Rows identify agents;
  columns identify rock coordinates. Each row uses that policy's first
  held-out episode under the fixed fitting/testing split, with all seven
  coordinates from the same history. Histories differ between agents.
  Predictions remain unprojected and unclipped, and all panels use
  common axis limits. The neglected coordinate departs from its Bayesian
  target while most other coordinates remain closely tracked.
  These episodes illustrate, rather than replace, the aggregate
  measurements in Figure~\ref{fig:rocksample-coordinates}.}
  \label{fig:rocksample-episodes}
\end{figure}

Figure~\ref{fig:rocksample-episodes} shows all seven belief coordinates
along the first held-out episode of each final policy, identifying neglected rocks beside well-tracked coordinates.

\end{document}